\documentclass[11pt]{article}
\usepackage[a4paper,margin=1in]{geometry}
\usepackage[T1]{fontenc}
\usepackage[utf8]{inputenc}
\usepackage{lmodern}
\usepackage{microtype}
\usepackage{amsmath,amssymb}
\usepackage{booktabs}
\usepackage{graphicx}
\usepackage{xcolor}
\usepackage[numbers,sort&compress]{natbib}
\usepackage{pgfplots}
\pgfplotsset{compat=1.17}
\usepackage[colorlinks=true,allcolors=blue!50!black]{hyperref}
\usepackage[capitalise,noabbrev]{cleveref}

\newcommand{\doo}{\mathrm{do}}
\newcommand{\pehe}{$\sqrt{\text{PEHE}}$}
\newcommand{\ours}{IPFN}


\pgfplotsset{
  ours/.style={very thick, blue!70!black, mark=*},
  tabs/.style={thick, orange!85!black, mark=square*},
  gbms/.style={thick, gray, mark=triangle*},
  dopfn/.style={thick, green!50!black, mark=diamond*, dashed},
  cpfn/.style={thick, red!70!black, mark=x, dashed},
  cfm/.style={thick, purple!70!black, mark=o, dashed},
  oursnf/.style={thick, blue!70!black, mark=o, densely dotted},
  tabsf/.style={thick, orange!85!black, mark=square, densely dotted},
  expdm/.style={thick, black, mark=star, densely dotted},
}

\title{Predict and Intervene: What Interventional Training Adds\\ to a Tabular Foundation Model}
\author{Andrija Petrovi\'c$^{1,3}$ \enspace Vasilije Todorovi\'c$^{2,3}$ \enspace Andreja Andreji\'c$^{1,3}$\\[2pt]
Milo\v{s} Mili\'cevi\'c$^{1,3,*}$ \enspace Emilija Stevanovi\'c$^{1,3}$\\[6pt]
{\small $^{1}$University of Belgrade, Faculty of Organizational Sciences, Jove Ili\'ca 154, 11000 Belgrade, Serbia}\\
{\small $^{2}$University of Belgrade, Faculty of Mathematics, Studentski trg 16, 11000 Belgrade, Serbia}\\
{\small $^{3}$Factory Group, Bulevar Mihajla Pupina 115a, 11070 Belgrade, Serbia}\\[2pt]
{\small $^{*}$Corresponding author: \texttt{milos.milicevic@factorygroup.com}}}
\date{}

\begin{document}
\maketitle

\begin{abstract}
Tabular foundation models predict $p(y \mid x)$, but questions about tables are often interventional. We ask what
interventional training adds to such a model. We add 1.2M zero-initialised parameters for intervention state,
experimental-row flags and column labels to TabPFN-3.5, and train all weights for one million steps on a prior over
structural causal models with paired factual and intervened units. The same weights can thus be compared with their
exact starting point, used as a plain S-learner, or queried with $\doo(\cdot)$; prediction-only controls probe the
role of the prior. We compare with fourteen baselines and with simple estimators given the same side information, on
synthetic, semi-synthetic and physical benchmarks, two built after the model was final. The trained model (\ours{})
estimates effects markedly better than its starting point on six of eight Do-PFN benchmark families (three with the
effect identified from pre-treatment covariates), more so where covariate overlap fails, and better than classical and
most amortised estimators. Most of the gain sits in the weights: used as a plain S-learner, they match or beat the
$\doo$-query on six families. But we designed our prior while inspecting this benchmark; on held-out studies from our
own prior the gain is small. The query matters where conditioning and intervening differ. On a blind physical system it
reports on average about half the spurious effect the baselines report, but for the same reason it shrinks real
randomised effects; overall it does no better there than halving the S-learner estimate. On a second physical system
it does tell causes from non-causes. With few treated units (RealCause Lalonde) it behaves like an S-learner and trails
T-learners. Side information matters most: 150 flagged experimental rows cut the error under hidden confounding from
0.46 to 0.13 (0.37 unflagged), but simple estimators given the same flag do as well or better. Ordinary prediction
costs about 4\% in pinball loss. Code and weights are released.
\end{abstract}

\section{Introduction}

Prior-data fitted networks (PFNs) \citep{muller2022pfn} turned tabular prediction into in-context learning: a
transformer trained once on synthetic tables returns the posterior predictive $p(y \mid x, D)$ for a new table $D$
without any fitting \citep{hollmann2023tabpfn,hollmann2025tabpfn,tabpfn35}. The quantity is observational. Users of
such a model nevertheless ask interventional questions of the same table --- what will the yield be \emph{if we raise}
the temperature, what will a customer do \emph{if we send} the e-mail --- and the only answer a predictor can give is
the naive what-if: put the new value into the row and predict. That answer is wrong whenever the column is correlated
with the outcome for a reason other than causing it, and nothing in the model's output says so.

A recent line of work trains PFNs for causal effects directly. Do-PFN \citep{robertson2025dopfn}, CausalPFN
\citep{balazadeh2025causalpfn} and CausalFM \citep{ma2025causalfm} are pretrained on simulated data-generating processes
and estimate conditional average treatment effects (CATE) in context. Their released models are special-purpose: each
takes a table with one designated binary treatment and is no longer a general tabular predictor.

This paper asks what interventional training adds to a tabular foundation model. We study the question through one
interventional fine-tuning run whose result can be compared with its own starting point. We start from the released
TabPFN-3.5 weights and add a small set of inputs that describe, per cell, whether a value was observed, is unknown,
or was set by intervention. Every added parameter is zero at initialisation, so the first training step starts from a
network whose output equals TabPFN-3.5 on every table. Training then uses a prior over structural causal models
(SCMs) \citep{pearl2009causality}. In each SCM the noise of a unit is frozen and the unit is evaluated twice, once as
observed and once under an intervention \citep{balke1994twin}. The resulting model, \ours{} (interventional PFN),
answers queries of the form ``the outcome of this unit if columns $S$ were set to $v$'' for any subset $S$ of columns.
We call this the $\doo$-query; with $S = \emptyset$ it is an ordinary prediction. \ours{} also accepts two pieces of
side information that practitioners often have. A flag marks the \emph{experimental rows}, the rows of the table that
come from an experiment. \emph{Column labels} state that a column is a cause or a non-cause of the outcome.

The design allows three kinds of comparison. Because every addition starts at zero, the trained network can be compared with
the exact network it started from. Because the interventional query is an input, the same weights can also be used
without it, as an ordinary S-learner. An S-learner is a single outcome model that takes the treatment as one input
and estimates the effect as the difference of its predictions at the two treatment values; a T-learner instead fits
one outcome model per treatment arm. We call the S-learner on the unmodified network the TabPFN-3.5 S-learner, and
the final weights used in the same way, without the new inputs, \ours{} used as a plain S-learner. Finally, branches
of the training run without one ingredient (ablation arms), or with prediction tasks only (prediction-only controls),
help to separate what the prior does from what the query does. The main benchmark is the synthetic one released with Do-PFN,
whose studies fall into eight families of causal structure (back-door, front-door, observed-mediator,
unobserved-confounder and others). We add semi-synthetic benchmarks (IHDP, ACIC, RealCause Lalonde), observational
samples with an experimental benchmark (Lalonde, Hillstrom), and two real physical systems from Causal Chambers
\citep{gamella2025chambers}, the light tunnel and the wind tunnel. We compare with fourteen baselines, from classical
to amortised estimators (\cref{sec:setup}). Throughout, covariate overlap means that treated and untreated units occur
at similar covariate values; where it fails, an effect cannot be estimated from comparable units and has to be
extrapolated.

\paragraph{Contributions and findings.}
\begin{itemize}
  \item \textbf{A testbed.} A zero-initialised extension of TabPFN-3.5 with 1.2M new parameters, trained for
        one million steps on an SCM prior, usable in three ways (starting point, plain S-learner, $\doo$-query), with
        two prediction-only controls and ablations run with two seeds. Code and weights are released. Ordinary
        prediction on 50 OpenML tables is about 4\% worse in pinball loss and 3\% in log-loss than TabPFN-3.5.
        The two prediction-only controls attribute half (at 4\% of training) to two thirds (at 62\%) of the loss at
        that point to the shift of prior, that is, to fine-tuning on a prior that differs from the one the starting
        network was trained on (\cref{sec:plain,sec:source}).
  \item \textbf{What interventional training buys.} With every method given the same information, \ours{} beats the
        TabPFN-3.5 S-learner on six of eight families of the Do-PFN benchmark, more so where covariate overlap fails,
        and beats classical and most amortised estimators (\cref{sec:cate}). Most of the gain is in the weights. On
        the observed-confounder families it grew most after study worlds entered the prior (\cref{sec:source}); these
        are tables shaped like an observational study, with one treatment, pre-treatment covariates and selection into
        treatment. Removing them makes the model significantly worse in both seeds on the back-door and common-effect
        families (\cref{sec:ablations}). A single
        prediction-only control is consistent with those worlds giving part of the gain and the interventional tasks
        the rest, but the differences are within run-to-run variation (\cref{sec:source}). The interventional
        distributions are close to calibrated on synthetic studies (\cref{sec:dist}).
  \item \textbf{What it does not buy.} Where overlap holds, as on IHDP and ACIC, the TabPFN-3.5 S-learner is as
        good as \ours{} (\cref{sec:cate}). The $\doo$-query itself matters only where conditioning and intervening
        differ; elsewhere \ours{} used as a plain S-learner does as well (\cref{sec:source}). On the wind tunnel
        and on the RealCause Lalonde tables, both constructed after the model was final, the default answer of the
        $\doo$-query is that of its prior (\cref{sec:blind}). That answer is nearly right for non-causes with a
        hidden common cause: on the wind tunnel it reports on average 0.51 standard deviations of the outcome (median
        0.14) for a spurious effect where the baselines report 0.84--1.16. For the same reason it is wrong for randomised true
        causes that most baselines handle (mean error 0.69 against 0.01--0.04 for most baselines). Over both kinds of
        case it does no better on the wind tunnel than halving the S-learner estimate; on the light tunnel, in
        contrast, it does tell causes from non-causes. Where the treated group is small, as on RealCause Lalonde, it
        behaves like an S-learner and trails T-learners.
  \item \textbf{What side information is worth, and to whom.} Flagging 150 experimental rows reduces the error of
        \ours{} under hidden confounding on the light tunnel, a real physical system, from 0.46 to 0.13 (0.37 with the
        same rows unflagged). Simple estimators given the same information do as well or better (\cref{sec:fusion}).
        Column labels are obeyed, whether right or wrong (\cref{sec:hints}).
  \item \textbf{Lessons for evaluating causal foundation models.} We use trivial reference estimators (a zero effect,
        a difference of arm means) and informed ones that receive the same side information, report overlap
        diagnostics, check our harness against published numbers of one competitor (CausalPFN), and test over
        configurations (distinct (treatment, outcome) pairs of a physical system) rather than over repeated draws of one
        configuration, which share data. We also diagnose why residual-based estimators (causal forest and linear
        double machine learning) and one amortised estimator fail on parts of the benchmark
        (\cref{sec:cate}).
\end{itemize}

\paragraph{How firm these findings are.} The comparisons on the Do-PFN benchmark are paired tests over many
studies, corrected for multiplicity (\cref{sec:setup}). On the studies first scored on the final model they agree
in direction, with one family fewer significantly better than the TabPFN-3.5 S-learner (\cref{app:tables}). Their
reach is narrower than their significance. We extended the prior during training after looking at intermediate
results, so only the two benchmarks of \cref{sec:blind} are blind, and on held-out studies of our own prior the gain
over the starting point is small. On the light tunnel, the cases with hidden confounding and with true causes rest on
six and nine configurations, and no difference there is significant (\cref{sec:chambers}); the non-cause cases of the
wind tunnel are not independent of each other (\cref{sec:blind}). Explanations of \emph{why} the weights improved
are tentative. The main model was trained once, each ablation arm twice and each prediction-only control once. Two
seeds of one arm can differ as much as many arms differ from the main run, and only the effects of the warm start and
of the study worlds hold in both seeds (\cref{sec:ablations}). \Cref{sec:limits} lists these limitations with
pointers. The negative findings are part of the answer: they locate
what interventional training currently adds beyond a strong predictor that is told the right things.

\section{Related work}

\paragraph{Tabular foundation models.} PFNs approximate Bayesian prediction by training a transformer on datasets drawn
from a prior \citep{muller2022pfn,nagler2023pfn}. TabPFN applied the idea to small tabular classification
\citep{hollmann2023tabpfn}, later versions to regression and larger tables \citep{hollmann2025tabpfn}; we build on the
openly released TabPFN-3.5 \citep{tabpfn35}. Other tabular foundation models scale in-context learning to larger
tables \citep{qu2025tabicl,ma2024tabdpt}, and LimiX \citep{limix2025} trains one structured-data model to answer
several kinds of query about a table. Their priors are themselves often SCMs, but the training target of TabPFN is
the observational conditional. Used as an S-learner, TabPFN is already a strong effect estimator
\citep{zhang2025tabpfncausal}, which our results confirm. Starting a new capability from zero-initialised additions to
a pretrained network follows a familiar pattern \citep{zhang2023controlnet,hu2022lora}.

\paragraph{Amortised causal inference.} Do-PFN \citep{robertson2025dopfn} trains a PFN on SCMs to predict the outcome
under an intervention on a binary treatment; CausalPFN \citep{balazadeh2025causalpfn} trains on data-generating
processes that satisfy ignorability and returns CATE with uncertainty; CausalFM \citep{ma2025causalfm} covers back-door,
front-door and instrumental-variable settings with separate models. Related amortised approaches predict
interventional distributions under uncertainty about the graph \citep{dhir2025mace}, learn effect estimators by
meta-prediction \citep{bynum2025blackbox}, transfer across interventions \citep{nilforoshan2023caml}, balance
covariates by attention \citep{zhang2024cina} or amortise structure learning \citep{lorch2022avici,ke2023csiva}.
Neural causal models make identification explicit \citep{xia2021ncm}; our model does not, and answers unidentified
queries from its prior. Our model differs from these approaches in three ways: it is warm-started from a general
tabular predictor and keeps most of that function, it is trained for interventions on any columns and value types,
and experimental rows and column labels are inputs.

\paragraph{Classical effect estimation.} Meta-learners \citep{kunzel2019xlearner}, double machine learning
\citep{chernozhukov2018dml}, the R-learner \citep{nie2021rlearner}, causal forests \citep{wager2018forest,athey2019grf},
doubly robust learners \citep{kennedy2023dr} and Bayesian tree ensembles \citep{hill2011bart,hahn2020bcf} estimate CATE
under unconfoundedness and overlap; overlap becomes fragile as the number of covariates grows
\citep{damour2021overlap}, and the inductive biases of S- and T-learners favour different regimes
\citep{curth2021catenets}. Conformal methods give intervals for individual effects \citep{lei2021conformal}. We include
four of the classical estimators through EconML \citep{econml} (X-learner, DR-learner, causal forest and linear double
machine learning), as well as BART, Bayesian causal forests and the neural DragonNet \citep{shi2019dragonnet}.
Combining observational and
experimental samples is a classical topic \citep{bareinboim2016fusion,kallus2018grounding,colnet2024review}; we use
one such estimator as a reference. Benchmarks for effect estimation have known weaknesses
\citep{curth2021benchmarks}, some of which we run into below.

\section{Method}\label{sec:method}

\subsection{Queries and estimands}

A table $D = \{(x_i, y_i)\}_{i=1}^{n}$ has $d$ feature columns and an outcome. Its rows are the \emph{context}; the
rows the model is asked about are \emph{query rows}. Each cell is in one of three basic states: its value was
\emph{observed}, is \emph{missing}, or was \emph{set by intervention}. In a context row, a cell set by intervention
holds a value assigned by an experiment. In a query row, it holds the value the user asks about.

A query is a row $x$ together with a set $S \subseteq \{1,\dots,d\}$ of columns and values $v$ to which they are set.
Write $Y(S{\leftarrow}v)$ for the potential outcome of a unit under that intervention, and $X_S$ for the unit's own
value of the intervened columns. In its basic form the query gives the model $S$, $v$ and the unit's other covariates
$x_{-S}$, and the model returns a distribution
\begin{equation}
  q_\theta\bigl(y \mid S{\leftarrow}v,\; x_{-S},\; D\bigr) \;\approx\; p\bigl(Y(S{\leftarrow}v) = y \mid X_{-S} = x_{-S},\; D\bigr),
  \label{eq:query}
\end{equation}
where $X_{-S}$ are the unit's other covariates \emph{as measured before the intervention}, that is, their factual
values. The unit's own value of $X_S$ is not part of this query. We call it the \emph{population query}: it describes
all units with covariates $x_{-S}$, whatever value of $X_S$ they actually had.

The meaning of the query depends on whether $X_{-S}$ contains descendants of $X_S$. If none of the other
covariates is affected by $X_S$, the query is the conditional interventional distribution
$p(y \mid \doo(x_S = v), x_{-S})$. If some are affected (a mediator in the table), the query conditions on the
mediator's factual value, while $Y(S{\leftarrow}v)$ is the outcome in the intervened world, in which the mediator may
take a different value. The query is then a counterfactual about units with those factual values. This is what a
user holding a row means by ``what if''. For a binary $X_S$ (a treatment) the mean of \cref{eq:query} gives
$\tau(x) = \mathbb{E}[Y(1) - Y(0) \mid X_{-S} = x_{-S}]$. When all of $X_{-S}$ is pre-treatment, $\tau(x)$ is the
conditional average treatment effect (CATE) that CATE estimators target. When $X_{-S}$ contains a mediator,
$\tau(x)$ is a different quantity, which CATE estimators are not designed for (\cref{sec:cate}). All methods are
scored against the same truth (\cref{app:estimands}).

Three optional pieces of information refine the query.
\begin{itemize}
  \item \emph{The unit's own value of $X_S$} (for example its observed treatment). The intervened cell is then in a
        fourth state, ``set by intervention with known factual value'', and the query also conditions on the value
        the unit actually had.
  \item \emph{The unit's factual outcome.} The query is then a counterfactual question about that unit.
  \item \emph{A marker that the other cells were measured after the intervention.} The query then conditions on
        their values in the intervened world. These differ from the factual values only for descendants of $X_S$.
\end{itemize}
With $S = \emptyset$ the query is ordinary prediction.

Two further kinds of side information describe the context. \emph{Column labels}: the user may attach to any column
one of three labels, unknown (default), cause of the outcome, or not a cause of the outcome, where ``cause'' means an
ancestor of the outcome in the causal graph. \emph{Experimental rows}: context rows whose values in some columns were
assigned by an experiment. Such a row is \emph{flagged} when its assigned cells are in the state ``set by
intervention'' and \emph{unflagged} when it is given as an ordinary row with all cells observed.

\paragraph{What the model approximates.} Following the PFN view \citep{muller2022pfn,nagler2023pfn}, minimising the
expected negative log-likelihood over tasks drawn from a prior $\pi$ over SCMs makes $q_\theta$ approximate the
posterior predictive
\begin{equation}
  p\bigl(Y(S{\leftarrow}v) \mid x_{-S}, D\bigr) = \int p\bigl(Y(S{\leftarrow}v) \mid x_{-S}, M\bigr)\, \pi(M \mid D)\, \mathrm{d}M ,
\end{equation}
where $M$ is an SCM and $\pi(M \mid D)$ its posterior given the table. This is Bayesian averaging over causal models
compatible with the table, not identification. When the data identify the effect, the posterior concentrates. When
they do not (a hidden confounder, no experimental rows), the answer is a prior-weighted mixture. Ideally the
predictive distribution then widens; in our experiments it does so only partly (interval coverage 0.46--0.92 on the
light tunnel, \cref{sec:chambers}). Experimental rows and column labels enter as additional evidence about $M$. Two
caveats apply to our model specifically. Its prior was changed during training (\cref{app:timeline}), so the network
approximates the posterior under the final prior $\pi$ only approximately. And we do not verify the approximation
against a case where the interventional posterior can be computed. The output is a distribution of the outcome, not
of an effect; an effect estimate is a difference of two predicted means (\cref{sec:query-use}).

\subsection{Architecture: a zero-initialised extension of TabPFN-3.5}

We keep the whole pretrained network (219M parameters): its cell embedding, the per-column and per-row attention
stages, the in-context learning blocks and the output heads (a discretised distribution for regression, class
probabilities for classification). We add 1.2M parameters at three places:
\begin{itemize}
  \item \textbf{Cell state.} An embedding of the four cell states defined above (observed, missing, set by
        intervention, set by intervention with known factual value) is added to the cell embedding
        of every context and query cell. For the fourth state, Fourier features of the factual value pass through a
        linear layer and are added as well. The state ``set by intervention'' carries both the $\doo$-value of a
        query and the flag of an experimental row.
  \item \textbf{Query-row markers.} A learned vector marks query rows. An embedding marks whether the row's other
        cells come from the pre- or the post-intervention world. An encoder of the factual outcome is added when
        that outcome is revealed.
  \item \textbf{Column labels.} An embedding of the label (cause / non-cause) is added to all cells of the column;
        ``unknown'' contributes nothing.
\end{itemize}
Almost all of the added parameters are in the encoder of the factual outcome. It serves only counterfactual
queries, which are trained but not benchmarked (\cref{sec:limits}). The inputs our experiments use (cell state, the
query-row vector, the pre-/post-intervention embedding, column labels) are a few embedding vectors and one linear
layer.

All added embeddings and the output layers of the added encoders are initialised at zero. Before training, the
forward pass therefore equals TabPFN-3.5's own forward pass on the same table. In that pass a $\doo$-value is
indistinguishable from an observed value, so the network gives the naive what-if. We verified that the outputs
coincide exactly. All weights, old and new, are then trained, the pretrained ones with a much smaller learning rate.

Three further components were tried and dropped, two of them in short runs (\cref{app:design}). The first is a
structure module that computes a ``causal role'' vector per column with an auxiliary ancestor-prediction loss. The
second is a head that predicts the distribution of the change in outcome (the ``effect head'' of \cref{app:design}).
The third, tried later at step 50{,}000, is a head that predicts how the other cells of the row move under the
intervention. None gave a meaningful improvement of the
interventional loss; the first slowed training by 20\%.

\subsection{Prior: structural causal models with paired units}

Each training task is one SCM with fixed mechanisms. A unit is its vector of exogenous noise, so the same unit can be
evaluated in the factual world and under a hard intervention. The training target for a query is the unit's outcome
in the intervened world; the other cells of the query row are, by default, the unit's factual values, as in
\cref{eq:query}. The generator draws four things: a world archetype (one of 18); a graph from 14 random families or
one of twelve canonical motifs (confounder, instrument, front-door, mediation, M-bias and others); mechanisms from 20
families; and noise from 18 distributions. Within a task, mechanism and noise families are mixed with sparse
Dirichlet weights. It checks for every edge that the
dependence is actually transmitted, so that ``cause'' and ``non-cause'' labels are exact. On top of the SCM a task
chooses the outcome and the visible columns, and a query design: interventions that differ per row, a fixed set of
interventions, or a dose sweep. It may add complications: experimental rows inside the context (rows generated under
intervention, with the assigned cells flagged), selection into the sample, shifted queries, measurement error and
missing values. Tables have up to 4{,}096 context rows and up to 1{,}024 columns under a budget on the number of
cells. Twelve percent of the tasks contain no intervention at all.

For each query row the view shown to the model is randomised. In 15\% of the rows the other cells come from the
post-intervention world. The factual value of the intervened cell is revealed in 70\% of the remaining rows. A random
part of the other cells is hidden in 15\% of the rows, and all of them in 5\%, which makes a marginal query about the
outcome under the intervention without any covariates. The factual outcome is revealed in 10\%. In 35\% of the tasks a
random subset of columns carries its true cause / non-cause label.

The prior was changed four times during training (\cref{app:timeline}). Besides the change at step 48{,}000
(interventions far outside the observed range), three ingredients were added because checks against real tables showed gaps. The first two are ablated in
\cref{sec:ablations}; the change at 48{,}000 and the third ingredient have no arm.
\begin{itemize}
  \item \textbf{Near-deterministic worlds} (14\% of tasks): formulas and rule systems without noise on the path to the
        outcome and with all its parents visible. Real tables contain such targets far more often than the base
        generator produced them: gradient boosting reaches $R^2 > 0.98$ on 24\% of 80 OpenML tables but on 7\% of
        generated tasks.
  \item \textbf{Study worlds} (10\%): one treatment column (two arms in 85\% of cases) and all other columns measured
        before treatment. The minority arm has 3--50\% of the rows. Selection into treatment ranges from random to
        almost deterministic (propensity AUC 0.5--0.99, the AUC with which the covariates predict the treatment).
        Effects range from exactly zero to large and are constant or heterogeneous, and 30\% of these worlds have a
        hidden confounder. This is the shape of IHDP, Lalonde and uplift data; the base generator produced it in about
        0.5\% of tasks.
  \item \textbf{Hard-study regime} (half of the study worlds, last 30\% of training): small treated groups (in most
        of these worlds the minority arm has 2--12\% of the rows), strong
        selection, outcomes with a point mass, and more null and constant effects.
\end{itemize}

\subsection{Training}

The loss is the negative log-likelihood of the outcome of every query row: the outcome in the intervened world for
interventional queries, the ordinary outcome otherwise. We train for one million steps with AdamW
\citep{loshchilov2019adamw} ($\beta = (0.9, 0.98)$, weight decay 0.01, gradient norm clipped at 1). The schedule is
cosine after 2{,}000 warm-up steps and ends at 2\% of the peak. There are two peak learning rates: $3\cdot10^{-4}$
for the new parameters and $10^{-5}$ for the pretrained ones. A step is one batch per GPU of tasks of equal shape
with about $9\cdot10^{5}$ cells (at most 64 tasks); data are generated on the fly. Training ran on six H200 GPUs,
at times four (eight for the first 54{,}000 steps), at 1.6 to 1.9 steps per second. The run was not a single uninterrupted schedule
on a fixed prior. The prior was extended at steps 48{,}000, 234{,}000, 482{,}000 and 700{,}000, and the column-label
input was switched on at 50{,}000; \cref{app:timeline} lists the changes. \Cref{app:prior} describes the prior in more
detail.

\subsection{How the experiments query the model}\label{sec:query-use}

\paragraph{Effect estimates.} For a binary treatment, \ours{} answers two $\doo$-queries per query unit, one for each
treatment value. The estimated effect $\hat\tau(x)$ is the difference of the two predicted means
(\cref{app:estimands}). Unless a section states otherwise, each query is the population query of \cref{eq:query}. The
treatment cell of the query row is in the state ``set by intervention'', the unit's own treatment is not given, and
the covariates are factual values marked as measured before the intervention. Where a section states that the query
includes the unit's own treatment, the treatment cell is in the fourth state instead
(\cref{sec:dist,sec:ablations,app:tables}). The factual outcome is never given in our experiments. The
post-intervention marker is used only on the continuous light tunnel, whose query rows were measured during an
experiment (\cref{sec:chambers}). For continuous doses the query sets the dose to each value asked about
(\cref{sec:dose}). At
inference on the effect benchmarks we average two passes, the second with permuted column order; OpenML and the
continuous light-tunnel results use one pass.

\paragraph{Three uses of the same weights.} Because every added input starts at zero, one network can be compared in
three uses. An \emph{S-learner} fits one outcome model with the treatment as an ordinary covariate and estimates the
effect as the difference of its predictions at the two treatment values; a \emph{T-learner} fits one model per arm.
\begin{itemize}
  \item \emph{The starting point}: the pretrained network itself, used as an S-learner. We call it the TabPFN-3.5
        S-learner (TabPFN-S in the tables). It is the naive what-if, and it equals \ours{} before training.
  \item \emph{\ours{} used as a plain S-learner} (``\ours{} as S'' in the tables): the final weights, with the
        treatment as an ordinary observed column that is overwritten with each treatment value for the query units.
        Every cell is in the state ``observed''; no row is flagged and no column is labelled. The forward pass is that
        of ordinary prediction.
  \item \emph{The $\doo$-query}: the final weights, queried as described above.
\end{itemize}
The first two uses differ only in the weights, and the last two only in the query. Comparing them separates what
fine-tuning did to the weights from what the new query adds (\cref{sec:source}).

\paragraph{Side information.} Experimental rows are flagged as defined above. Because the flag is per cell, different
rows may have different columns assigned. In our experiments column labels are applied to the intervened column only.
Flags and labels are withheld unless a section or table states that they are given (\cref{sec:setup}).

\section{Experiments}\label{sec:experiments}

This section asks what interventional training changes in the model we start from, and where the change helps or hurts.
\Cref{sec:setup} defines the methods, benchmarks, metrics and conventions that all later subsections use. All results
are for the final checkpoint (step 1{,}000{,}000) unless a different training step is stated, as in the ablations,
the controls and the training trajectories.

\subsection{Setup}\label{sec:setup}

\paragraph{Baselines.} (i) \emph{TabPFN-S / TabPFN-T}: S- and T-learners (\cref{sec:query-use}) on the unmodified
TabPFN-3.5; TabPFN-S is the starting point, that is, the naive what-if. (ii) \emph{GBM-S / GBM-T}: the same two learners with gradient boosting
\citep{pedregosa2011sklearn} fitted on each table. (iii) Four classical estimators from EconML \citep{econml} with
boosted nuisance models: the X-learner \citep{kunzel2019xlearner}, the DR-learner \citep{kennedy2023dr}, a causal
forest on residualised outcome and treatment \citep{athey2019grf} and linear double machine learning (linear DML)
\citep{chernozhukov2018dml}. (iv) BART with the treatment as a covariate \citep{hill2011bart}, Bayesian causal forests
(BCF) \citep{hahn2020bcf} and DragonNet \citep{shi2019dragonnet}. (v) Three amortised estimators, run with their
public code and weights: Do-PFN \citep{robertson2025dopfn}, CausalPFN \citep{balazadeh2025causalpfn} and CausalFM
\citep{ma2025causalfm}. (vi) Two trivial references: $\hat\tau = 0$ and the difference of the arm means (``Diff.\
means'' in the tables). (vii) \emph{\ours{} as S}: our final weights used as a plain S-learner
(\cref{sec:query-use}), with no cell in the state ``set by intervention''. This separates what the fine-tuned weights do from what the new
query does (\cref{sec:source}). The same weights used as a T-learner (\emph{\ours{} as T}) appear in
\cref{tab:cate-full,tab:realcause}. The baselines are not tuned, with one exception; \cref{app:baselines} states it and
gives all settings.

\paragraph{Benchmarks and estimands.} (a) \emph{Do-PFN studies}: the synthetic datasets released with Do-PFN. They
cover eight causal structures with 100 datasets (studies) each. We call them the back-door, front-door,
observed-confounder, observed-confounder (small), mediator-and-confounder, unobserved-confounder, observed-mediator and
common-effect families; the observed-confounder (small) family, named as in the Do-PFN release, is the row
``Obs.\ confounder (small)'' in the tables, and
together with the observed-confounder family it forms the two observed-confounder families. Every unit has an
observational and an interventional outcome generated with the same noise, so the individual effect
$Y_i(1) - Y_i(0)$ is known. Up to 1{,}500 rows form the context and up to 500 the queries. This generator was written
independently of ours and is the training distribution of one competitor, Do-PFN. Our prior contains the same
canonical motifs (confounder, front-door, mediator) among many other structures.
(b) \emph{IHDP} \citep{hill2011bart}: the 100 standard replications with the usual split of 672 and 75 units
\citep{shalit2017}; the truth is the noiseless conditional effect. (c) \emph{ACIC 2016} \citep{dorie2019acic}: the ten
simulations distributed with the \texttt{causallib} package (79 columns after encoding), five random splits each into
1{,}500 context and 500 query units. Results are averaged over the splits, and the simulation is the unit of every
test. (d) \emph{Causal Chambers} \citep{gamella2025chambers}: a light tunnel built as real hardware, in which the
effect of changing a variable is known from the device's own experiments (\cref{sec:chambers}). (e) \emph{Lalonde}
\citep{lalonde1986,dehejia1999} and \emph{Hillstrom} \citep{hillstrom2008}: observational samples whose true average
effect is known from a randomised trial (\cref{sec:rct}). (f) \emph{Doses}: a small constructed benchmark for
continuous and joint interventions (\cref{sec:dose}). (g) 50 OpenML tables \citep{vanschoren2014openml} for ordinary
prediction (\cref{sec:plain}). (h) Two benchmarks that were added after the model was final and run once
(\cref{sec:blind}): the \emph{wind tunnel} of Causal Chambers, and the \emph{RealCause} versions of Lalonde
\citep{neal2020realcause}. \Cref{app:estimands} lists, per benchmark, what the query contains and what the truth is.

\paragraph{Same information for every method.} Each method receives the same context rows and, for every query unit,
the same covariates. \ours{} is asked the population query of \cref{eq:query}: the intervention and the unit's
covariates, without its own observed treatment, so it conditions on exactly what the baselines condition on. Giving
\ours{} its own treatment as well changes medians by at most 0.014, but is significantly worse on five families and
better on one (\cref{app:tables}). That variant is used in \cref{sec:dist,sec:ablations} and \cref{app:tables}. Side
information (experimental rows and column labels, \cref{sec:method}) comes in two kinds; in our experiments the
experimental rows are those whose treatment was assigned at random, flagged or unflagged as defined there. Side
information is withheld from every method in \cref{sec:cate}, in the binary form of \cref{sec:chambers} and in the
unlabelled, unflagged results of \cref{sec:blind}. It is studied separately in \cref{sec:fusion,sec:hints}, where baselines that
can use it receive it too.

\paragraph{Cases and configurations.} A \emph{case} is the unit over which a table takes medians and tests: a study, a
replication, a simulation or a tunnel configuration. On the two Causal Chambers tunnels a \emph{configuration} is one
(treatment, outcome) pair of the device within one kind of case (true cause, non-cause with the common causes hidden,
non-cause with the common causes in the table, hidden confounder; \cref{sec:chambers,sec:blind}). Some configurations
are drawn several times with different rows; a \emph{draw} is one sample of context and query rows for a
configuration. The draws of one configuration share data, so we average them first and report medians and tests over
configurations. A \emph{repetition} is a resample of a real dataset (Lalonde, Hillstrom).

\paragraph{Metrics and tests.} For individual effects we report \pehe{} (PEHE: precision in estimation of
heterogeneous effects), the root mean squared error of the estimated effect over the query units. For average effects we report the absolute error of the estimated average effect. Both
are in standard deviations of the outcome, measured on the context rows (on the Causal Chambers tunnels, on the whole
reference run), unless a caption states other units. Tables
show the median over cases unless the caption states otherwise. Other scores (pinball loss, interval coverage, RMSE
of a predicted outcome) are defined where they are used. Comparisons with \ours{} are paired over cases with the
Wilcoxon signed-rank test and corrected for multiplicity with the Holm procedure within each table, at level 0.05. In
every table, $^{\dagger}$ marks a method that is significantly better than the reference and $^{\ast}$ one that is
significantly worse. The reference is \ours{} unless the caption names another. The test is on paired differences, so
it can disagree with the order of two close medians. Where the repetitions of a benchmark share data, we report no
tests.

\paragraph{What was seen during development.} The prior was extended during training in response to intermediate
results (\cref{app:timeline}), so the benchmarks are not blind. Studies 31--100 of each Do-PFN family and the 100
IHDP replications were scored for the first time on the final model (results in \cref{app:tables}); ten IHDP
replications from another release were scored during development. The dose benchmark, the distributional scores and all reference estimators with side information
were added after training. The light tunnel was seen during development, except a set of held-out experiments in its
continuous form (\cref{sec:chambers}). Its hidden-confounder cases were rebuilt after the model was final, from data
seen during development (\cref{app:blind}). Only the two benchmarks of \cref{sec:blind} are blind, and only in
their data. Their construction was fixed in code before any method was run on them (\cref{app:blind}). But it repeats the construction of the
light-tunnel benchmark and uses the Lalonde study, both of which were seen during development.

\subsection{Ordinary prediction is largely preserved}\label{sec:plain}

Does interventional training cost ordinary prediction? Queried with no intervention, \ours{} is an ordinary tabular
predictor, so it can be compared directly with the network it started from.

\begin{table}[t]
\centering\small
\caption{Ordinary prediction on 50 OpenML tables (25 regression, 25 classification; up to 600 rows per table, split
2:1 into context and test rows; one forward pass). \ours{} is queried without any intervention. Pinball loss is
averaged over the quantiles 0.1, 0.25, 0.5, 0.75 and 0.9, in standard deviations of the context outcome. Lower rows,
all at step 40{,}000: the warm-start ablation arm trained from random weights (\cref{sec:ablations}), the
warm-started main run, and the early control fine-tuned on ordinary prediction tasks only (evaluated in a second run,
\cref{sec:plain}).}\label{tab:openml}
\begin{tabular}{lrrrr}
\toprule
 & \multicolumn{2}{c}{Regression} & \multicolumn{2}{c}{Classification} \\
\cmidrule(lr){2-3}\cmidrule(lr){4-5}
 & pinball loss & median $R^2$ & accuracy & log-loss \\
\midrule
TabPFN-3.5 & 0.1006 & 0.792 & 0.8774 & 0.2773 \\
\ours{} (final) & 0.1047 & 0.780 & 0.8757 & 0.2852 \\
\midrule
\ours{} from random weights, step 40{,}000 & 0.1435 & 0.641 & 0.8295 & 0.3789 \\
\ours{} warm-started, step 40{,}000 & 0.1058 & 0.786 & 0.8728 & 0.2849 \\
Control: prediction tasks only, step 40{,}000 & 0.1032 & 0.783 & 0.8748 & 0.2813 \\
\bottomrule
\end{tabular}
\end{table}

\paragraph{The cost is small but consistent.} \ours{} is slightly worse than its starting point on all four metrics of
\cref{tab:openml}. Pinball loss is 4.1\% higher and log-loss 2.8\% higher; the median $R^2$ falls from 0.792 to 0.780
and accuracy by 0.2 percentage points. Per table, \ours{} is better in pinball loss on 24\% of the regression tables
and in log-loss on 40\% of the classification tables. The gap opens within the first twenty thousand steps and then
stays between 4\% and 6.1\% (4.8\% at step 20{,}000, 6.1\% at 100{,}000, 4.1\% at the end). On the four tables
with almost deterministic targets that motivated part of our prior, TabPFN-3.5 was still ahead at 32\% of training on
all four, on two of them by a factor of 1.5 or more (\cref{app:tables}). We tested only tables of this size, and only one forward pass per model, not TabPFN's default
ensemble.

\paragraph{Shift of prior or new inputs?} All pretrained weights are fine-tuned on a prior that differs from
TabPFN-3.5's own. Part of the loss could therefore be a shift of prior and not interference from the new inputs. An
early control separates the two: TabPFN-3.5 fine-tuned for 40{,}000 steps on the same schedule and the same first-phase
prior, but on ordinary prediction tasks only, with no $\doo$-query and no flagged rows (last row of
\cref{tab:openml}). The control loses 2.6\% in pinball loss and 1.5\% in log-loss, against 5.2\% and 2.7\% for the
main run at the same step. The same split holds when both are evaluated with two ensemble members (2.3\% against
4.7\%). About half of the early loss is therefore a shift of prior, and about half comes with the interventional
tasks. All percentages are against the TabPFN-3.5 score of the same evaluation run; the control was evaluated in a
second run, in which TabPFN-3.5 scored 0.8768 in accuracy and 0.2771 in log-loss. The control ran on six GPUs where the main run used eight up
to that step, so it saw about three quarters of the tasks, which if anything favours it.

Interventional training thus costs a few percent of ordinary predictive accuracy, and roughly half of the early cost
comes from the change of prior rather than from the interventional tasks.

\subsection{Heterogeneous effects on synthetic and semi-synthetic studies}\label{sec:cate}

When every method receives the same information, is \ours{} a better estimator of heterogeneous effects than its
starting point and than dedicated estimators? \Cref{tab:cate} gives the main comparison. Errors of the average effect,
means, and the subset first scored on the final model are in \cref{app:tables}.

\begin{table}[t]
\centering
\caption{Heterogeneous effects with the same information for every method (population query for \ours{}, no side
information): median \pehe{} in standard deviations of the outcome (lower is better). Top: eight families of the
Do-PFN generator, 100 studies each. Bottom: IHDP out of sample and ACIC 2016. Bold: best in the row. $^{\dagger}$:
significantly better than \ours{}, $^{\ast}$: significantly worse (paired Wilcoxon, Holm-corrected within the table).
Medians are over the studies a method completed (the classical estimators skip 24 studies with fewer than six rows in
an arm); tests use the studies both methods completed.}\label{tab:cate}
\resizebox{\textwidth}{!}{\begin{tabular}{lrrrrrrrrrrrrrr}
\toprule
 & \ours{} & \ours{} as S & TabPFN-S & TabPFN-T & GBM-S & X-learner & DR-learner & BART & BCF & DragonNet & Do-PFN & CausalPFN & CausalFM & $\hat\tau{=}0$ \\
\midrule
Back-door & 0.090 & 0.059$^{\dagger}$ & 0.114$^{\ast}$ & 0.563$^{\ast}$ & 0.139$^{\ast}$ & 0.174$^{\ast}$ & 0.261$^{\ast}$ & 0.135$^{\ast}$ & 0.142$^{\ast}$ & 0.418$^{\ast}$ & \textbf{0.031}$^{\dagger}$ & 0.541$^{\ast}$ & 0.418$^{\ast}$ & 0.127 \\
Front-door & 0.094 & 0.070 & 0.103 & 0.484$^{\ast}$ & 0.154$^{\ast}$ & 0.172$^{\ast}$ & 0.268$^{\ast}$ & 0.160$^{\ast}$ & 0.121$^{\ast}$ & 0.360$^{\ast}$ & \textbf{0.040}$^{\dagger}$ & 0.547$^{\ast}$ & 0.477$^{\ast}$ & 0.156$^{\ast}$ \\
Obs.\ confounder & 0.124 & 0.131 & 0.217$^{\ast}$ & 0.413$^{\ast}$ & 0.404$^{\ast}$ & 0.269$^{\ast}$ & 0.487$^{\ast}$ & 0.238$^{\ast}$ & 0.345$^{\ast}$ & 0.338$^{\ast}$ & \textbf{0.044}$^{\dagger}$ & 0.468$^{\ast}$ & 0.629$^{\ast}$ & 0.568$^{\ast}$ \\
Obs.\ confounder (small) & 0.124 & 0.129 & 0.215$^{\ast}$ & 0.432$^{\ast}$ & 0.464$^{\ast}$ & 0.222$^{\ast}$ & 0.545$^{\ast}$ & 0.240$^{\ast}$ & 0.411$^{\ast}$ & 0.434$^{\ast}$ & \textbf{0.049}$^{\dagger}$ & 0.497$^{\ast}$ & 0.670$^{\ast}$ & 0.585$^{\ast}$ \\
Mediator + confounder & 0.171 & 0.209 & 0.255$^{\ast}$ & 0.426$^{\ast}$ & 0.441$^{\ast}$ & 0.257$^{\ast}$ & 0.523$^{\ast}$ & 0.253$^{\ast}$ & 0.450$^{\ast}$ & 0.630$^{\ast}$ & \textbf{0.090}$^{\dagger}$ & 0.622$^{\ast}$ & 0.511$^{\ast}$ & 0.575$^{\ast}$ \\
Unobs.\ confounder & 0.398 & 0.840$^{\ast}$ & 0.833$^{\ast}$ & 1.013$^{\ast}$ & 0.634$^{\ast}$ & 0.729$^{\ast}$ & 0.891$^{\ast}$ & 0.668$^{\ast}$ & 0.670$^{\ast}$ & 0.939$^{\ast}$ & \textbf{0.304}$^{\dagger}$ & 0.931$^{\ast}$ & 0.432 & 0.366 \\
Obs.\ mediator & 0.126 & 0.382$^{\ast}$ & 0.604$^{\ast}$ & 0.185$^{\ast}$ & 0.282$^{\ast}$ & 0.157 & 0.858$^{\ast}$ & 0.363$^{\ast}$ & 0.900$^{\ast}$ & 0.627$^{\ast}$ & \textbf{0.083}$^{\dagger}$ & 0.160 & 1.503$^{\ast}$ & 2.033$^{\ast}$ \\
Common effect & 0.026 & 0.025$^{\dagger}$ & 0.025 & 0.027 & 0.116$^{\ast}$ & 0.095$^{\ast}$ & 0.113$^{\ast}$ & 0.054$^{\ast}$ & 0.057$^{\ast}$ & 0.090$^{\ast}$ & \textbf{0.020} & 0.045$^{\ast}$ & 0.456$^{\ast}$ & 0.590$^{\ast}$ \\
\midrule
IHDP (100 repl.) & 0.092 & \textbf{0.090} & 0.101 & 0.128$^{\ast}$ & 0.371$^{\ast}$ & 0.421$^{\ast}$ & 0.441$^{\ast}$ & 0.331$^{\ast}$ & 0.357$^{\ast}$ & 0.185$^{\ast}$ & 0.892$^{\ast}$ & 0.116$^{\ast}$ & 1.016$^{\ast}$ & 1.500$^{\ast}$ \\
ACIC 2016 (10 sim.) & 0.163 & 0.159 & 0.160 & \textbf{0.147} & 0.343 & 0.304 & 0.335 & 0.379 & 0.242 & 0.347 & 0.810 & 0.237 & 0.664 & 0.867 \\
\bottomrule
\end{tabular}
}
\end{table}

\paragraph{Against the model it started from.} \ours{} is significantly better than the TabPFN-3.5 S-learner on six of
the eight families. The margins are largest where a plain predictor is structurally wrong: on the observed-mediator
family (0.126 against 0.604) and on the unobserved-confounder family (0.398 against 0.833). On the latter, where
nothing identifies the effect, the trivial estimate $\hat\tau = 0$ (0.366) is as accurate as \ours{} (0.398). On the
front-door and common-effect families, on IHDP and on ACIC the two are statistically indistinguishable. Two caveats
apply to the comparisons in this table. First, the covariates of the two mediator families (mediator-and-confounder
and observed-mediator) include a variable measured after treatment, and the estimand conditions on its factual value
(\cref{sec:method}). CATE estimators are built for pre-treatment covariates, so on these two rows the comparison
measures whether a method targets this estimand at all, not how well it estimates under its own assumptions. Second,
CausalFM, whose public checkpoint was trained on back-door structures, is used outside that range on every family
except the back-door one.

\paragraph{Where the gain is.} The advantage of \ours{} grows as covariate overlap fails. In most of these studies the
treatment is close to a deterministic function of the covariates. For each study we estimate the \emph{overlap
share}: the share of context rows without overlap, that is, whose cross-fitted propensity lies outside
$[0.02, 0.98]$ (gradient-boosting classifier, three-fold cross-fitting). The median share is 0.80, and it exceeds 0.9
in 42\% of the studies; it is near zero in the common-effect and unobserved-confounder families and 0.85 or more in
the other six. \Cref{tab:overlap} stratifies the studies by this share. In the stratum where overlap holds, which
consists almost entirely of the common-effect and unobserved-confounder families, the medians of \ours{} and the
TabPFN-3.5 S-learner are close (0.056 and 0.050); this pooled median hides the unobserved-confounder family, where
\ours{} has less than half the error of the TabPFN-3.5 S-learner (\cref{tab:cate}). The advantage of \ours{} appears
as overlap disappears (0.131 against 0.255 in the last stratum). Without overlap the effect cannot be estimated from
comparable units and has to be extrapolated from the fitted outcome function, so these strata reward a prior that
resembles the Do-PFN generator.

\paragraph{Within families.} Because the share is near zero in two families and high in the other six, the strata
nearly coincide with families, so we also compare within families (\cref{fig:overlap} in \cref{app:tables}). We split each of the six
low-overlap families at a share of 0.9 and take the median ratio of the \pehe{} of \ours{} to that of the TabPFN-3.5
S-learner. The ratio is lower above the split in five of them: back-door 0.80 to 0.69, front-door 0.92 to 0.69,
observed-confounder 0.81 to 0.53, mediator-and-confounder 0.88 to 0.72 and observed-mediator 1.12 to 0.10. It is
unchanged in the observed-confounder (small) family (0.72 and 0.75). A least-squares regression of the per-study log-ratio on
the share, with one intercept per family, has a negative slope (bootstrap with 2{,}000 resamples of studies within
families). In the six low-overlap families the ratio is multiplied by 0.39 from share 0 to 1 (95\% bootstrap interval
0.31--0.48), but without the two mediator families only by 0.73 (0.58--0.91). \ours{} is ahead in both halves of most
families, so missing overlap is one source of the gain, not the only one.

\begin{table}[t]
\centering\small
\caption{Median \pehe{} on the Do-PFN studies, in standard deviations of the outcome, stratified by the overlap share
(the share of context rows without overlap, \cref{sec:cate}; number of studies in brackets). The 24 studies with fewer
than six rows in an arm are left out. Bold: best in the column.}\label{tab:overlap}
\begin{tabular}{lrrrr}
\toprule
 & $<10\%$ (196) & 10--50\% (100) & 50--90\% (152) & $>90\%$ (328) \\
\midrule
\ours{} & 0.056 & 0.115 & 0.146 & 0.131 \\
\ours{} as S & 0.050 & 0.108 & 0.135 & 0.190 \\
TabPFN-S & 0.050 & 0.154 & 0.223 & 0.255 \\
GBM-S & 0.170 & 0.304 & 0.395 & 0.363 \\
X-learner & 0.169 & 0.246 & 0.254 & 0.207 \\
DR-learner & 0.232 & 0.427 & 0.501 & 0.525 \\
Causal forest & 0.160 & 2.359 & 11.6 & 5.247 \\
BART & 0.099 & 0.181 & 0.233 & 0.269 \\
BCF & 0.104 & 0.289 & 0.281 & 0.420 \\
DragonNet & 0.134 & 0.308 & 0.582 & 0.582 \\
Do-PFN & \textbf{0.049} & \textbf{0.077} & \textbf{0.069} & \textbf{0.050} \\
CausalPFN & 0.087 & 0.379 & 0.601 & 0.515 \\
CausalFM & 0.428 & 0.476 & 0.536 & 0.657 \\
$\hat\tau{=}0$ & 0.476 & 0.487 & 0.330 & 0.520 \\
\bottomrule
\end{tabular}

\end{table}

\paragraph{Against classical estimators.} \ours{} is significantly better than the X-learner, the DR-learner, BART,
Bayesian causal forests and DragonNet on every Do-PFN family except one (the X-learner on the observed-mediator
family, a tie), and on IHDP; the same holds for the causal forest and linear DML (\cref{tab:cate-full}). Missing
overlap also explains how the classical estimators fail. The causal forest and linear DML divide by a residual
treatment variance close to zero and explode, while the X-learner, and the DR-learner with its clipped propensity, do
not. On IHDP and ACIC the same four estimators behave normally (\cref{tab:cate-full}). On ACIC,
with ten simulations as cases, \ours{} and the two TabPFN-3.5 learners have the lowest errors (0.15--0.16, against
0.24--0.38 for the classical estimators in \cref{tab:cate}), but no difference survives the correction for the size
of the table.

\paragraph{Against amortised estimators.} CausalPFN and CausalFM are significantly worse than \ours{} on most rows.
The ties are CausalPFN on the observed-mediator family and on ACIC, and CausalFM on the unobserved-confounder family
and on ACIC. Do-PFN is the opposite case. On its own generator it is significantly better than \ours{} on seven
families and tied on the eighth, and it has the lowest median in every overlap stratum. Its errors have a heavier
tail, so by the mean instead of the median \ours{} is ahead on six of the eight families (\cref{tab:mean}). Outside
its generator Do-PFN is far behind (IHDP 0.892, ACIC 0.810). These tables have 25 and 79 covariates; its prior, as we
read the paper, contains graphs of at most 10 nodes in the first version and 60 in the second.

\paragraph{Are the competitors run correctly?} We checked the harness in three ways. First, CausalPFN on the 100 IHDP
replications gives a mean \pehe{} of 0.58 in the original outcome units, the value its authors report
($0.58 \pm 0.07$); in the same units \ours{} has 0.53 and the TabPFN-3.5 S-learner 0.45 (\cref{app:tables}). Second,
Do-PFN called on the raw table fails on datasets whose outcome has a small scale. Over the 776%

studies that every method completes, its mean error is 6.3 standard deviations, and 4.3\% of the studies are off by
more than three (\cref{tab:tails}). Standardising the outcome before the call removes most of this and lowers its
median error from 0.077 to 0.053; this is the setting we report everywhere. A tail remains (2.2\% of studies
above three standard deviations, against 0.3\% for \ours{}). Third, CausalFM is competitive on its own test tables
(\cref{app:tables}) but not elsewhere, which fits its training range (second caveat above; \cref{app:baselines}). Its
inputs are standardised as in its example.

With the same information as every baseline, \ours{} improves on its starting point mainly where overlap fails and
beats the classical estimators and two of the three amortised ones on most rows, but trails Do-PFN in medians on
Do-PFN's own generator.

\begin{table}[t]
\centering\small
\caption{Distribution of \pehe{} (in standard deviations of the outcome) over the Do-PFN studies completed by every
method: quantiles, share of studies above three standard deviations, mean and maximum. ``Do-PFN (raw outcome)'':
Do-PFN called without standardising the outcome. Bold: best in the column.}\label{tab:tails}
\begin{tabular}{lrrrrrr}
\toprule
 & median & 90th pct. & 95th pct. & share $>3$ sd & mean & max \\
\midrule
\ours{} & 0.116 & 0.543 & 0.838 & \textbf{0.3}\% & \textbf{0.24} & \textbf{7.5} \\
\ours{} as S & 0.130 & 1.017 & 1.461 & 0.6\% & 0.36 & \textbf{7.5} \\
TabPFN-S & 0.188 & 1.211 & 1.727 & 1.5\% & 0.46 & \textbf{7.5} \\
X-learner & 0.205 & 0.962 & 1.456 & 0.4\% & 0.40 & \textbf{7.5} \\
BART & 0.216 & 0.958 & 1.336 & 0.6\% & 0.40 & 7.6 \\
BCF & 0.281 & 1.453 & 1.935 & 1.0\% & 0.55 & 7.6 \\
DragonNet & 0.419 & 1.384 & 1.829 & 1.7\% & 0.67 & 10.7 \\
Do-PFN & \textbf{0.053} & \textbf{0.419} & \textbf{0.759} & 2.2\% & 0.45 & 40.1 \\
Do-PFN (raw outcome) & 0.077 & 0.727 & 1.686 & 4.3\% & 6.28 & 2084 \\
CausalPFN & 0.415 & 1.354 & 1.639 & 0.6\% & 0.59 & \textbf{7.5} \\
CausalFM & 0.541 & 1.575 & 2.252 & 2.4\% & 0.79 & 7.6 \\
$\hat\tau{=}0$ & 0.470 & 2.054 & 2.465 & 2.4\% & 0.80 & 7.7 \\
\bottomrule
\end{tabular}

\end{table}

\subsection{Where the gain comes from: the weights or the query?}\label{sec:source}

\ours{} differs from TabPFN-3.5 in two ways: its pretrained weights were fine-tuned on our prior, and it is asked a
different question through new inputs. Which of the two produces the gain of \cref{sec:cate}? The column ``\ours{} as
S'' in \cref{tab:cate} (\cref{sec:query-use}) separates them.

\paragraph{On most families the fine-tuned weights carry the gain.} As an S-learner, \ours{} is as accurate as with the
$\doo$-query on the front-door family, the two observed-confounder families and the mediator-and-confounder family.
It is significantly \emph{more} accurate on the back-door and common-effect families (0.059 against 0.090 on
back-door), and on IHDP and ACIC the two are within 0.005. On these benchmarks most of the improvement over the
TabPFN-3.5 S-learner is therefore a property of the weights and does not need the new inputs. In the stratum with the
least overlap (\cref{tab:overlap}), used as an S-learner, \ours{} recovers half of it (0.190, between 0.131 for the $\doo$-query
and 0.255 for TabPFN-3.5); that stratum also contains the mediator families. The $\doo$-query is decisive in three
places. Two are the families where conditioning and intervening differ in a way the table reveals nothing about: the
observed-mediator family (0.126 against 0.382 as an S-learner) and the unobserved-confounder family (0.398 against
0.840). The third is non-causes in the two physical systems (\cref{sec:chambers,sec:blind}).

\paragraph{When the gain appears during training.} \Cref{tab:traj} follows both uses over the checkpoints of the main
run. For the first 200{,}000 steps the $\doo$-query is \emph{worse} than the TabPFN-3.5 S-learner on the
observed-confounder families (on the observed-confounder family, 0.29--0.32 against 0.22), and at 400{,}000 it is
about equal. On the observed-mediator and unobserved-confounder families it is much better from the first checkpoint on.
Both uses improve on the observed-confounder families between steps 400{,}000 and 700{,}000. In this stretch study
worlds (\cref{sec:method}) entered the prior (step 482{,}000; \cref{app:timeline}). The arm that continues from that
step without study worlds (first seed) is consistent with this link (last rows of \cref{tab:traj}); in the ablation
over both seeds the difference on the observed-confounder families is not significant (\cref{sec:ablations}). At step 620{,}000 on the observed-confounder
family it has 0.193 with the $\doo$-query and 0.171 as an S-learner, where the main run has 0.126 and 0.147. The
advantage in the low-overlap strata of \cref{tab:overlap} is thus plausibly an effect of a prior that contains such studies,
larger for the $\doo$-query than for the weights used as a predictor.

\begin{table}[t]
\centering\small
\caption{Median \pehe{} (in standard deviations of the outcome) on four Do-PFN families over the checkpoints of the
main run. Each checkpoint is used as a plain S-learner (``as S'') and with the population query (``do''); 100 studies
per family. Last rows: the main run, the ablation arm without study worlds (first seed), and the late control trained
on prediction tasks only (study worlds included, no $\doo$-queries), at the step where both arms end; both leave the
main run at step 482{,}000. No marks; the tests quoted in the text are paired Wilcoxon tests over the 100 studies of
each family.}\label{tab:traj}
\resizebox{\textwidth}{!}{\begin{tabular}{lrrrrrrrr}
\toprule
 & \multicolumn{2}{c}{Back-door} & \multicolumn{2}{c}{Obs.\ confounder} & \multicolumn{2}{c}{Obs.\ mediator} & \multicolumn{2}{c}{Unobs.\ confounder} \\
\cmidrule(lr){2-3}\cmidrule(lr){4-5}\cmidrule(lr){6-7}\cmidrule(lr){8-9}
Training step & as S & do & as S & do & as S & do & as S & do \\
\midrule
TabPFN-3.5 (step 0) & 0.114 & -- & 0.217 & -- & 0.604 & -- & 0.833 & -- \\
40{,}000 & 0.141 & 0.301 & 0.198 & 0.303 & 0.304 & 0.206 & 0.825 & 0.539 \\
100{,}000 & 0.084 & 0.264 & 0.215 & 0.321 & 0.366 & 0.175 & 0.800 & 0.483 \\
200{,}000 & 0.083 & 0.257 & 0.170 & 0.290 & 0.353 & 0.137 & 0.838 & 0.435 \\
400{,}000 & 0.070 & 0.177 & 0.170 & 0.206 & 0.405 & 0.131 & 0.824 & 0.459 \\
700{,}000 & 0.065 & 0.093 & 0.132 & 0.128 & 0.387 & 0.122 & 0.834 & 0.430 \\
1{,}000{,}000 & 0.059 & 0.090 & 0.131 & 0.124 & 0.382 & 0.126 & 0.840 & 0.398 \\
\midrule
620{,}000, main run & 0.061 & 0.107 & 0.147 & 0.126 & 0.381 & 0.142 & 0.839 & 0.439 \\
620{,}000, without study worlds & 0.069 & 0.147 & 0.171 & 0.193 & 0.371 & 0.114 & 0.842 & 0.436 \\
620{,}000, study worlds as prediction tasks only & 0.089 & 0.123 & 0.159 & 0.166 & 0.506 & 0.371 & 0.914 & 0.792 \\
\bottomrule
\end{tabular}
}
\end{table}

\paragraph{Prediction tasks alone.} Fine-tuning on our prior changed the weights through ordinary prediction tasks
(12\%) and interventional queries (88\%) at once. A late control separates the two. It continues from step 482{,}000
to 620{,}000 with the study worlds, but on ordinary prediction tasks only, with no $\doo$-query and no flagged rows
(last row of \cref{tab:traj}). Used as an S-learner, it recovers part of the gain on the observed-confounder families
(0.159 on the observed-confounder family, between 0.171 without study worlds and 0.147 in the main run). On neither
observed-confounder family is its difference to the main run significant, but it is significantly worse than the main
run on the back-door family (0.089 against 0.061) and the front-door family (0.090 against 0.082). With the $\doo$-query it stays behind the main run on both
observed-confounder families (0.166 against 0.126 and 0.207 against 0.133, $p\le0.007$). In 138{,}000 steps without
interventional queries it also loses most of what the query had learned on the observed-mediator and
unobserved-confounder families (0.371 against 0.142 and 0.792 against 0.439). Seeing the study worlds as prediction
tasks may thus account for part of the gain of the weights; the rest, and the gain of the $\doo$-query, appears to need
the interventional tasks, which also have to stay in the mix for the query to keep working. This control is a single
run. On OpenML the late control ends 2.7\% behind TabPFN-3.5 in pinball loss, the main run at the same step 4.2\% and
the arm without study worlds 5.9\% (same protocol as \cref{tab:openml}). \Cref{tab:abl} compares the same 620{,}000
checkpoints on 30 studies per family with the unit's own treatment given, so its numbers differ from those of
\cref{tab:traj}.

Most of the gain over the starting point therefore lies in the fine-tuned weights and grew on the
observed-confounder families once study worlds entered the prior; the $\doo$-query adds to it where conditioning and intervening differ, and only
while interventional tasks stay in training.

\subsection{Is the interventional distribution right?}\label{sec:dist}

\ours{} returns a distribution of the outcome, not only a mean. Is that distribution right? The Do-PFN studies store,
for every query unit, the outcome realised under the intervention it received, so the predicted distribution can be
scored. In this subsection the query of \ours{} includes the unit's own treatment (\cref{sec:setup}).
\Cref{tab:dist} reports the pinball loss averaged over the 19 quantiles $0.05, 0.10, \dots, 0.95$ (a finer grid than
in \cref{tab:openml}; twice this value approximates the continuous ranked probability score, CRPS) and the coverage
and width of central intervals.

The intervals of \ours{} are close to their nominal coverage. Over all 800 studies they cover 51\%, 81\% and 91\% at
nominal 50\%, 80\% and 90\%. Per family the 80\% interval covers between 75\% (unobserved-confounder family) and 86\%
(the two mediator families). The observational conditional of TabPFN-3.5, read as interventional, covers 46\%, 73\%
and 83\%, and has a higher pinball loss on 76\% of the studies; on the unobserved-confounder family its 80\% interval
covers 39\%. Do-PFN, on its own generator, is equally well calibrated (82\% for 80\%) and sharper: its pinball loss is
lower than that of \ours{} on 70\% of the studies. Quantile gradient boosting has a median pinball loss of 0.140 and
covers 54\% at nominal 80\%.

On these studies \ours{} gives nearly calibrated interventional distributions, better than the
observational conditional read as interventional, but less sharp than Do-PFN on Do-PFN's own generator.

\begin{table}[t]
\centering
\caption{Interventional distributions on the Do-PFN studies (\ours{} queried with the unit's own treatment): median
pinball loss (in standard deviations of the outcome), mean coverage of the central 50\%, 80\% and 90\% intervals, and
median width of the 80\% interval. ``conditional'': the observational predictive distribution of the starting
model, read as interventional; ``GBM, quantile'': quantile gradient boosting. Bold: lowest pinball loss in the
row.}\label{tab:dist}
\resizebox{\textwidth}{!}{\begin{tabular}{l rrrrr rrrrr rrrrr rrrrr}
\toprule
 & \multicolumn{5}{c}{\ours{}, do-query} & \multicolumn{5}{c}{Do-PFN} & \multicolumn{5}{c}{TabPFN-3.5, conditional} & \multicolumn{5}{c}{GBM, quantile} \\
\cmidrule(lr){2-6}\cmidrule(lr){7-11}\cmidrule(lr){12-16}\cmidrule(lr){17-21}
 & pinball & 50\% & 80\% & 90\% & width & pinball & 50\% & 80\% & 90\% & width & pinball & 50\% & 80\% & 90\% & width & pinball & 50\% & 80\% & 90\% & width \\
\midrule
All 800 studies & 0.066 & 0.51 & 0.81 & 0.91 & 0.62 & \textbf{0.044} & 0.55 & 0.82 & 0.91 & 0.39 & 0.092 & 0.46 & 0.73 & 0.83 & 0.83 & 0.140 & 0.32 & 0.54 & 0.64 & 0.66 \\
\midrule
Back-door & 0.043 & 0.50 & 0.80 & 0.90 & 0.42 & \textbf{0.032} & 0.58 & 0.85 & 0.94 & 0.31 & 0.061 & 0.58 & 0.86 & 0.93 & 0.72 & 0.083 & 0.39 & 0.63 & 0.74 & 0.47 \\
Front-door & 0.042 & 0.48 & 0.79 & 0.91 & 0.41 & \textbf{0.030} & 0.57 & 0.85 & 0.93 & 0.27 & 0.056 & 0.59 & 0.87 & 0.94 & 0.57 & 0.083 & 0.35 & 0.57 & 0.68 & 0.47 \\
Obs.\ confounder & 0.068 & 0.52 & 0.81 & 0.91 & 0.61 & \textbf{0.031} & 0.59 & 0.85 & 0.93 & 0.30 & 0.089 & 0.55 & 0.85 & 0.93 & 0.93 & 0.135 & 0.30 & 0.52 & 0.60 & 0.58 \\
Obs.\ confounder (small) & 0.053 & 0.50 & 0.80 & 0.90 & 0.57 & \textbf{0.023} & 0.60 & 0.86 & 0.93 & 0.22 & 0.081 & 0.56 & 0.83 & 0.91 & 0.93 & 0.148 & 0.28 & 0.46 & 0.55 & 0.51 \\
Mediator + confounder & 0.074 & 0.57 & 0.86 & 0.94 & 0.85 & \textbf{0.044} & 0.49 & 0.76 & 0.85 & 0.36 & 0.110 & 0.35 & 0.62 & 0.77 & 0.67 & 0.155 & 0.23 & 0.45 & 0.56 & 0.58 \\
Unobs.\ confounder & \textbf{0.201} & 0.44 & 0.75 & 0.87 & 1.76 & 0.207 & 0.45 & 0.75 & 0.86 & 1.56 & 0.348 & 0.22 & 0.39 & 0.49 & 1.11 & 0.269 & 0.28 & 0.49 & 0.61 & 1.27 \\
Obs.\ mediator & 0.124 & 0.54 & 0.86 & 0.95 & 1.37 & \textbf{0.117} & 0.51 & 0.80 & 0.90 & 1.00 & 0.313 & 0.34 & 0.63 & 0.80 & 2.58 & 0.290 & 0.29 & 0.48 & 0.57 & 1.53 \\
Common effect & \textbf{0.024} & 0.50 & 0.81 & 0.91 & 0.22 & \textbf{0.024} & 0.60 & 0.86 & 0.93 & 0.23 & \textbf{0.024} & 0.49 & 0.79 & 0.89 & 0.21 & 0.050 & 0.46 & 0.73 & 0.83 & 0.39 \\
\bottomrule
\end{tabular}
}
\end{table}

\subsection{Real interventions: the light tunnel}\label{sec:chambers}

Does the $\doo$-query help on a real physical system, where the effect of an intervention is measured and not
simulated? The Causal Chambers light tunnel \citep{gamella2025chambers} is a physical device with three coloured light
sources, polarisers and several light sensors. What happens under an intervention is known from the device's own
experiments. We use it in two forms: a binary form, on which every competitor can be run, and the native continuous
form.

\paragraph{Binary form.} A continuous variable $X$ is turned into the treatment ``$X$ above its median'', so that every
competitor can be run. The estimand is the difference of the mean outcome between the two halves of the
distribution of $X$ under intervention. The context has 1{,}000 rows of the reference run, in which the light sources vary
independently, and 300 rows are queries. Each configuration (\cref{sec:setup}) is drawn twice, or five times for the
hidden-confounder cases. There are four kinds of case (\cref{tab:chambers}): true cause, non-cause with the common
causes hidden, non-cause with the common causes in the table, and hidden confounder. \emph{True cause}: $X$ is a light source. The reference run is itself a randomised experiment, and the truth is the
difference of group means. \emph{Non-cause}: $X$ is the reading of another sensor. It moves with the outcome because
both see the same light, but changing that sensor's setting leaves the outcome alone, so the true effect is zero.
The light sources, which are the common causes, are either hidden or in the table. \emph{Hidden confounder}: $X$ is a
light source, and the context keeps only reference rows in which it moves together with a second source; that source
is then removed from the table. The truth is the effect in the whole reference run. For these cases 30 or 150
experimental rows, drawn at random from the reference run, can be added to the context; in the binary form they are
given to every method unflagged (the continuous form flags them for \ours{}, \cref{tab:chambers-cont}). These cases replace a first version whose truth was not unconfounded (\cref{app:blind}).

\begin{table}[t]
\centering
\caption{Light tunnel, binary treatment, no side information for any method: median absolute error of the estimated
average effect, in standard deviations of the outcome, over configurations (number of configurations in brackets;
the draws of a configuration are averaged first). The extra experimental rows are given to all methods as ordinary,
unflagged rows. Bold: best in the row. $^{\dagger}$/$^{\ast}$: significantly better/worse than \ours{}; no tests in the two rows
with extra rows, where our tests use \ours{} with flagged rows as the reference (\cref{tab:fusion}).}\label{tab:chambers}
\resizebox{\textwidth}{!}{\begin{tabular}{lrrrrrrrrrrrrrr}
\toprule
 & \ours{} & \ours{} as S & TabPFN-S & TabPFN-T & GBM-S & X-learner & BART & BCF & DragonNet & Do-PFN & CausalPFN & CausalFM & $\hat\tau{=}0$ & Diff.\ means \\
\midrule
Non-cause, common causes hidden (22) & 0.785 & 1.488$^{\ast}$ & 1.493$^{\ast}$ & 1.498$^{\ast}$ & 1.408$^{\ast}$ & 1.487$^{\ast}$ & 1.496$^{\ast}$ & 1.493$^{\ast}$ & 1.457$^{\ast}$ & 1.377$^{\ast}$ & 1.501$^{\ast}$ & 1.332$^{\ast}$ & \textbf{0.000}$^{\dagger}$ & 1.492$^{\ast}$ \\
Non-cause, common causes in the table (22) & 0.028 & 0.029 & 0.066$^{\ast}$ & 0.099$^{\ast}$ & 0.510$^{\ast}$ & 0.055$^{\ast}$ & 0.046$^{\ast}$ & 0.041 & 0.222$^{\ast}$ & 0.112$^{\ast}$ & 0.085$^{\ast}$ & 0.185$^{\ast}$ & \textbf{0.000}$^{\dagger}$ & 1.492$^{\ast}$ \\
Hidden confounder (6) & 0.457 & 0.582 & 0.612 & 0.628 & 0.589 & 0.638 & 0.633 & 0.632 & 0.628 & 0.515 & 0.634 & \textbf{0.431} & 0.769 & 0.638 \\
\quad + 30 experimental rows, not flagged (6) & 0.440 & 0.576 & 0.591 & 0.607 & 0.541 & 0.613 & 0.618 & 0.614 & 0.614 & 0.501 & 0.619 & \textbf{0.423} & 0.769 & 0.624 \\
\quad + 150 experimental rows, not flagged (6) & \textbf{0.366} & 0.483 & 0.514 & 0.539 & 0.480 & 0.540 & 0.548 & 0.546 & 0.524 & 0.437 & 0.552 & 0.381 & 0.769 & 0.552 \\
True cause, randomised (9) & 0.073 & 0.030 & 0.023 & 0.021 & 0.050 & \textbf{0.020} & 0.022 & 0.025 & 0.029 & 0.046 & 0.022 & 0.089 & 0.770 & 0.026 \\
\bottomrule
\end{tabular}
}
\end{table}

\paragraph{Binary results.} Without side information \ours{} reduces spurious effects of non-causes, but it also
shrinks the effect of a true cause. Every baseline reports a large spurious effect for a non-cause whose
common causes are hidden (1.3--1.5 standard deviations); \ours{} reports about half of it (0.79). When the common
causes are in the table the case is adjustable, and apart from the trivial $\hat\tau = 0$, \ours{} and \ours{} as S are the
most accurate methods (0.028 and 0.029). Under hidden confounding all methods are far off: most baselines by 0.58--0.64, which is the
size of the confounding bias, \ours{} by 0.46, CausalFM by 0.43 and $\hat\tau = 0$ by 0.77. With six configurations
none of these differences is significant. Unflagged experimental rows help no method much (with 150 of them, 0.37 for
\ours{} and 0.51 for the TabPFN-3.5 S-learner). On true causes \ours{} has about three times the error of most
baselines (0.073 against 0.020--0.030; with nine configurations not significant after correction). It shrinks real
effects, as one would expect from a model that entertains the possibility of confounding in data it has not been told
are randomised; \cref{sec:hints} tests this reading.

\paragraph{Continuous form.} In the native form of the benchmark the context is the reference run, and the queries
are rows of an experiment in which one variable was actually changed. The model is told $\doo(X = \text{value})$ and
predicts another sensor of the same row. \Cref{tab:chambers-cont} reports the error of the predicted outcome and the
coverage of the 80\% interval. When the variable is a cause, \ours{} is more accurate than the naive what-if of
TabPFN-3.5 (0.69 against 0.88), and its intervals cover 92\% instead of 66\%. When it is not a cause, the naive what-if
follows the variable and is confidently wrong (error 2.47, coverage 11\%). \ours{} is only somewhat better (2.07,
56\%), and a boosting model fitted without the column scores 1.00. Under hidden confounding, flagged experimental
rows lower the error of \ours{} from 0.810 to 0.710 and raise its coverage from 0.56 to 0.80 (\cref{sec:fusion}
studies the flag in the binary form). These experiments were inspected during development. On held-out experiments
that were not (last rows of \cref{tab:chambers-cont}), the errors of \ours{} and the naive what-if are 1.04 against
1.34 for causes (4 pairs) and 1.26 against 1.43 for non-causes (53 pairs), with \ours{} interval coverage of 0.46
(causes) and 0.55 (non-causes) (nominal 0.80); a boosting model fitted without the column scores 0.99 on the
non-causes.

On real data the $\doo$-query thus reduces the spurious effects of non-causes without removing them, and for the same
reason it shrinks the measured effects of true causes in the binary form.

\begin{table}[t]
\centering\small
\caption{Light tunnel, continuous interventions: RMSE of the predicted outcome in standard deviations of the
reference run, and coverage of the nominal 80\% interval, averaged over (experiment, target) pairs (number of pairs
in brackets); one forward pass. ``naive'': the naive
what-if of the starting model (\cref{sec:query-use}). Last rows: experiments not inspected during development. With
the label ``not a cause'' \ours{} scores 1.00 (coverage 0.85) on the non-causes, as does boosting without the column.}\label{tab:chambers-cont}
\begin{tabular}{lrrrr}
\toprule
 & \multicolumn{2}{c}{\ours{}} & \multicolumn{2}{c}{TabPFN-3.5, naive} \\
\cmidrule(lr){2-3}\cmidrule(lr){4-5}
 & RMSE & cov. & RMSE & cov. \\
\midrule
Cause (28 pairs) & 0.686 & 0.92 & 0.882 & 0.66 \\
Non-cause (35) & 2.072 & 0.56 & 2.474 & 0.11 \\
Hidden confounder (6) & 0.810 & 0.56 & 0.832 & 0.52 \\
\quad + 30 experimental rows, flagged for \ours{} & 0.729 & 0.78 & 0.825 & 0.53 \\
\quad + 150 experimental rows, flagged for \ours{} & 0.710 & 0.80 & 0.796 & 0.60 \\
\midrule
Held-out experiments: cause (4 pairs) & 1.036 & 0.46 & 1.336 & 0.23 \\
Held-out experiments: non-cause (53) & 1.258 & 0.55 & 1.428 & 0.20 \\
\bottomrule
\end{tabular}
\end{table}

\subsection{Experimental rows: what the flag is worth, and to whom}\label{sec:fusion}

\begin{figure}[t]
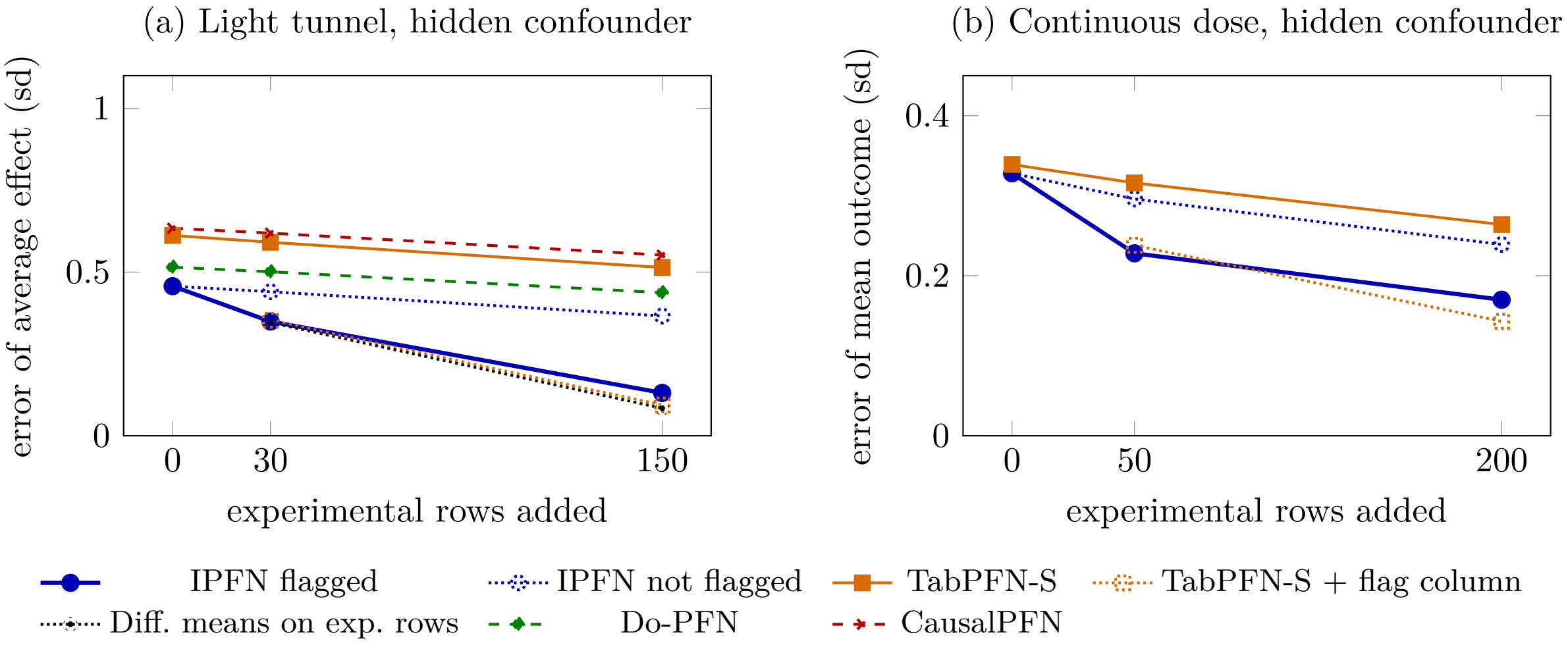

\centering
\begin{tikzpicture}
\begin{axis}[width=0.47\textwidth, height=5.2cm, xlabel={experimental rows added}, ylabel={error of average effect (sd)},
  title={(a) Light tunnel, hidden confounder}, xtick={0,30,150}, ymin=0, ymax=1.1,
  legend to name=explegend, legend columns=4, legend style={font=\footnotesize, draw=none, /tikz/every even column/.append style={column sep=6pt}},
  title style={font=\small}, label style={font=\small}, tick label style={font=\small}]
\input{tables/fig_exp_a}
\legend{\ours{} flagged, \ours{} not flagged, TabPFN-S, TabPFN-S + flag column, Diff.\ means on exp.\ rows, Do-PFN, CausalPFN}
\end{axis}
\end{tikzpicture}\hfill
\begin{tikzpicture}
\begin{axis}[width=0.47\textwidth, height=5.2cm, xlabel={experimental rows added}, ylabel={error of mean outcome (sd)},
  title={(b) Continuous dose, hidden confounder}, xtick={0,50,200}, ymin=0, ymax=0.45,
  title style={font=\small}, label style={font=\small}, tick label style={font=\small}]
\input{tables/fig_exp_b}
\end{axis}
\end{tikzpicture}

\smallskip
\pgfplotslegendfromname{explegend}
\caption{Experimental rows under hidden confounding; errors in standard deviations of the outcome. (a) Real data:
median absolute error of the average effect over six light-tunnel configurations. (b) Synthetic continuous dose
(\cref{sec:dose}): median error of the mean outcome over 40 worlds. Methods that are told which rows are experimental
(\ours{} flagged, TabPFN-S with a flag column, difference of means on those rows) improve alike; methods that are not
told improve less.}\label{fig:exp}
\end{figure}

\ours{} can be told which context rows are experimental (flagged rows, \cref{sec:method}). What is this flag worth, and is \ours{} better at using it than other methods?
\Cref{tab:fusion} and \cref{fig:exp} separate three questions: what the flag does for \ours{}, whether other methods
can use the same information, and whether the observational rows are needed at all. The reference estimators are an
S-learner that receives the flag as an additional column and is queried at ``experimental'', an S-learner fitted on
the experimental rows only, the difference of means on the experimental rows, and experimental grounding
\citep{kallus2018grounding}, which corrects an observational T-learner with a linear model fitted on the experimental
rows.

\begin{table}[t]
\centering
\caption{Experimental rows under hidden confounding (``exp.\ rows'': the experimental rows; ``grounding'':
experimental grounding). Light tunnel: median absolute error of the average effect over six configurations (30
draws); dose (\cref{sec:dose}): median error of the mean outcome over 40 worlds; Hillstrom and Lalonde
(\cref{sec:rct}): mean absolute error over 20 repetitions, without tests because the repetitions share data. Light
tunnel and dose errors are in standard deviations of the outcome, Hillstrom and Lalonde errors in the units of
\cref{tab:rct}. Bold: best in the row. $^{\dagger}$/$^{\ast}$: significantly better/worse than \ours{} with flagged
rows.}\label{tab:fusion}
\resizebox{\textwidth}{!}{\begin{tabular}{lrrrrrrrrr}
\toprule
 & \multicolumn{2}{c}{\ours{}} & \multicolumn{3}{c}{TabPFN-3.5 S-learner} & \multicolumn{2}{c}{GBM S-learner} & \multicolumn{2}{c}{exp.\ rows only} \\
\cmidrule(lr){2-3}\cmidrule(lr){4-6}\cmidrule(lr){7-8}\cmidrule(lr){9-10}
 & flagged & not flagged & not told & flag column & exp.\ rows & flag column & exp.\ rows & diff.\ means & grounding \\
\midrule
Light tunnel + 30 exp.\ rows & 0.349 & 0.440 & 0.591 & 0.353 & \textbf{0.273} & 0.531 & 0.769 & 0.346 & 0.446 \\
Light tunnel + 150 exp.\ rows & 0.131 & 0.366 & 0.514 & 0.094 & 0.086 & 0.096 & 0.123 & \textbf{0.084} & 0.116 \\
\midrule
Dose + 50 exp.\ rows & \textbf{0.228} & 0.296$^{\ast}$ & 0.316$^{\ast}$ & 0.238 & 0.375$^{\ast}$ & 0.340$^{\ast}$ & 0.586$^{\ast}$ & -- & -- \\
Dose + 200 exp.\ rows & 0.170 & 0.239$^{\ast}$ & 0.264$^{\ast}$ & \textbf{0.143}$^{\dagger}$ & 0.193$^{\ast}$ & 0.269$^{\ast}$ & 0.330$^{\ast}$ & -- & -- \\
\midrule
Hillstrom + 50 exp.\ rows & 0.022 & 0.033 & 0.023 & 0.019 & 0.043 & \textbf{0.016} & 0.045 & 0.070 & 0.066 \\
Hillstrom + 300 exp.\ rows & 0.021 & 0.034 & 0.019 & \textbf{0.017} & 0.032 & \textbf{0.017} & 0.031 & 0.038 & 0.038 \\
Lalonde + 60 exp.\ controls (USD) & 1086 & 748 & 1529 & -- & -- & -- & -- & \textbf{597} & -- \\
\bottomrule
\end{tabular}
}
\end{table}

\paragraph{The flag is what matters for \ours{}.} With 150 flagged rows the error of \ours{} on the light tunnel falls
from 0.46 to 0.13; with the same rows unflagged it is 0.37. On the dose benchmark with 200 rows the flag is worth
0.07 standard deviations (0.170 against 0.239). A thousand confounded rows outvote 150 clean ones unless the model
knows which are which.

\paragraph{Simple estimators use the same information as well or better.} On the light tunnel the difference of
means on the 150 experimental rows has an error of 0.08, the TabPFN-3.5 S-learner fitted on those rows alone 0.09,
the same learner with a flag column 0.09 and grounding 0.12, against 0.13 for \ours{}. With six configurations none
of the differences is significant. With 30 rows the picture is mixed: the TabPFN-3.5 learners, the difference of
means and grounding have 0.27--0.45, and \ours{} 0.35. The dose benchmark requires learning a dose--response
function, so a difference of means does not apply. There the S-learner with a flag column ties \ours{} with 50 rows
and is significantly better with 200 (0.143 against 0.170). On Hillstrom the methods that keep the observational rows
are within noise of each other, and the experimental rows alone are too few. On Lalonde the flag \emph{hurts}
\ours{} (1{,}086 against 748 USD unflagged). There the flagged rows are controls of an experiment whose population
differs from the survey that supplies the other controls, and the flag does not express this difference. The
difference of means between the treated and those experimental controls is an experimental estimate; with 60 controls
its error is 597 USD.

What the model offers is the interface: a per-cell flag (\cref{sec:query-use}), and no estimator has to be chosen. In short, experimental rows help exactly those methods that are told about them,
and \ours{} is not better at using them than a strong predictor with an indicator column.

\subsection{Column labels}\label{sec:hints}

What does a column label do, and what happens when it is wrong? Column labels (\cref{sec:method}) were always correct
during training. \Cref{tab:hints} applies the label to the intervened column of the
light-tunnel cases, once correctly and once wrongly.

\paragraph{\ours{} follows the label, right or wrong.} A correct ``not a cause'' removes the spurious effect (0.79 to
0.02), which is the same as reporting zero. A correct ``cause'' recovers part of the shrinkage on true causes (0.073
to 0.045). A wrong label is followed too, though not completely. Told that a real cause is not one, \ours{} reports
little effect (error 0.60, against 0.77 for $\hat\tau = 0$); on the wind tunnel this wrong label overshoots
(\cref{tab:wt}). Told that a spurious cause is real, it reports more of the spurious effect (1.02, against 1.49 for
the plain S-learner). Under hidden confounding the correct label ``cause'' makes the estimate slightly worse, because
it removes the model's doubt without removing the confounding. Labels are therefore assumptions imposed by the user,
comparable to choosing an adjustment set. The model's answers under the two labels are a crude sensitivity analysis
(see \citet{cinelli2020sensitivity} for a principled one): a large gap between ``if it is a cause'' and ``if it is
not'' says that the table cannot settle the question.

\paragraph{Flagging all rows of a randomised case.} Telling \ours{} that \emph{all} rows of a randomised true-cause
case are experimental reduces its error from 0.073 to 0.038 (TabPFN-S: 0.023; last row of \cref{tab:hints}); a
residual shrinkage remains. This supports reading the shrinkage in \cref{tab:chambers} as caution about confounding.

\begin{table}[t]
\centering\small
\caption{Light tunnel, binary treatment: \ours{} with the label on the intervened column, correct or wrong. Median
absolute error of the average effect, in standard deviations of the outcome, over configurations (number of
configurations in brackets). Bold: best in the row. $^{\dagger}$/$^{\ast}$: significantly better/worse than
unlabelled \ours{}.}\label{tab:hints}
\resizebox{\textwidth}{!}{\begin{tabular}{lrrrrr}
\toprule
 & \ours{} & + correct label & + wrong label & $\hat\tau{=}0$ & TabPFN-S \\
\midrule
Non-cause, common causes hidden (22) & 0.785 & 0.020$^{\dagger}$ & 1.016$^{\ast}$ & \textbf{0.000}$^{\dagger}$ & 1.493$^{\ast}$ \\
Non-cause, common causes in the table (22) & 0.028 & 0.003$^{\dagger}$ & 0.046$^{\ast}$ & \textbf{0.000}$^{\dagger}$ & 0.066$^{\ast}$ \\
Hidden confounder (6) & \textbf{0.457} & 0.521 & 0.640 & 0.769 & 0.612 \\
\quad + 150 experimental rows, flagged (6) & 0.131 & \textbf{0.077} & 0.402 & 0.769 & 0.514 \\
True cause, randomised (9) & 0.073 & 0.045 & 0.603$^{\ast}$ & 0.770$^{\ast}$ & \textbf{0.023} \\
\quad all rows flagged as experimental (9) & 0.038 & -- & -- & 0.770 & \textbf{0.023} \\
\bottomrule
\end{tabular}
}
\end{table}

\subsection{Continuous doses and joint interventions}\label{sec:dose}

The amortised competitors take one binary treatment. Can \ours{} handle continuous doses and two columns set jointly,
and is it accurate there? To test such interventions we constructed a small benchmark from explicit structural
equations unrelated to our training prior: a continuous dose selected on observed covariates, one of five
dose--response shapes with an effect modifier, optionally a hidden variable that drives both dose and outcome, and
optionally two doses that are set jointly (\cref{app:dose}). The truth $\mathbb{E}[Y(v) \mid x]$ is known.
\Cref{tab:dose} reports the error of the predicted mean outcome (level) and of the predicted difference between two
doses (contrast). EconML's estimators for continuous treatments (causal forest and linear DML) model the effect as
linear in the dose and give contrasts only.

\begin{table}[t]
\centering\small
\caption{Continuous doses (40 worlds per row, 300 query units, two dose draws per unit): median error of the
predicted mean outcome (level) and of the predicted difference between two doses (contrast), in standard deviations
of the outcome. Bold: lowest level error and lowest contrast error in the row. $^{\dagger}$/$^{\ast}$: significantly
better/worse than \ours{}. Results with experimental rows are in \cref{tab:fusion}.}\label{tab:dose}
\resizebox{\textwidth}{!}{\begin{tabular}{l rrr rrrrr}
\toprule
 & \multicolumn{3}{c}{Level error} & \multicolumn{5}{c}{Contrast error} \\
\cmidrule(lr){2-4}\cmidrule(lr){5-9}
 & \ours{} & TabPFN-S & GBM-S & \ours{} & TabPFN-S & GBM-S & Causal forest & Linear DML \\
\midrule
All drivers observed, one dose & 0.090 & \textbf{0.065}$^{\dagger}$ & 0.195$^{\ast}$ & 0.074 & \textbf{0.061}$^{\dagger}$ & 0.190$^{\ast}$ & 0.440$^{\ast}$ & 0.446$^{\ast}$ \\
All drivers observed, two doses jointly & 0.112 & \textbf{0.083}$^{\dagger}$ & 0.221$^{\ast}$ & 0.111 & \textbf{0.089}$^{\dagger}$ & 0.248$^{\ast}$ & 0.574$^{\ast}$ & 0.613$^{\ast}$ \\
Hidden confounder & \textbf{0.328} & 0.339$^{\ast}$ & 0.378$^{\ast}$ & \textbf{0.405} & 0.436$^{\ast}$ & 0.451$^{\ast}$ & 0.531$^{\ast}$ & 0.544$^{\ast}$ \\
\bottomrule
\end{tabular}
}
\end{table}

The interface handles doses and two columns set at once, but it is not more accurate when the dose is unconfounded
given the table. When everything that drives the dose is in the table, the TabPFN-3.5 S-learner is significantly
\emph{better} than \ours{} (0.065 against 0.090 for one dose, 0.083 against 0.112 for two). With a hidden confounder
and no experimental rows \ours{} is slightly better (0.328 against 0.339). The estimators that are linear in the dose
are far behind on these non-linear responses.

\ours{} thus accepts doses and joint interventions, but on this benchmark it is ahead of the S-learner only
under hidden confounding, and only slightly.

\subsection{Observational data with experimental ground truth}\label{sec:rct}

\begin{table}[t]
\centering
\caption{Observational samples with an experimental benchmark: mean absolute error of the estimated average effect
over 20 repetitions. Lalonde: effect on the treated in USD (experimental benchmark 1{,}794, with a standard error of
about 630). Hillstrom: effect on the visit rate (experimental benchmark 0.045). No tests: the repetitions share data.
Bold: lowest in the row.}\label{tab:rct}
\resizebox{\textwidth}{!}{\begin{tabular}{lrrrrrrrrrrrrrrrr}
\toprule
 & \ours{} & TabPFN-S & TabPFN-T & GBM-S & GBM-T & X-learner & DR-learner & Causal forest & Linear DML & BART & BCF & DragonNet & Do-PFN & CausalPFN & CausalFM & Diff.\ means \\
\midrule
Lalonde, survey controls (USD) & 901 & 1166 & 478 & 1220 & 1293 & 1132 & 3501 & 2231 & 3148 & 1983 & 2704 & 871 & 3405 & \textbf{432} & 4883 & 17010 \\
\midrule
Hillstrom, confounder observed & 0.026 & 0.014 & 0.033 & 0.022 & 0.016 & 0.015 & 0.023 & 0.016 & 0.017 & 0.012 & 0.014 & 0.017 & \textbf{0.010} & 0.012 & 0.052 & 0.029 \\
Hillstrom, confounder hidden & 0.034 & 0.025 & 0.048 & \textbf{0.014} & 0.022 & 0.022 & 0.020 & 0.021 & 0.022 & 0.020 & 0.023 & 0.019 & 0.015 & 0.019 & 0.051 & 0.029 \\
\bottomrule
\end{tabular}
}
\end{table}

Do the synthetic results carry over to real observational data whose true average effect is known from a randomised
trial? \emph{Lalonde} pairs the 185 treated units of a job-training experiment with controls from an unrelated
survey. The estimand is the effect on the treated, and the experimental estimate is the benchmark
\citep{dehejia1999}. Each repetition draws 1{,}315 of the 2{,}490 survey controls. \emph{Hillstrom} is a randomised
e-mail campaign. From it we cut a confounded sample of 1{,}500 customers by biased sampling on the covariate that best
predicts the outcome, and then either keep or hide that covariate. The binary outcome is treated as a regression
target by all methods. The query units are customers held out at random from the trial, so the trial-wide effect is
the right truth even though the context is a biased sample.

\Cref{tab:rct} is, with \cref{tab:realcause}, the least favourable comparison for \ours{}. On Lalonde CausalPFN and the T-learner on TabPFN-3.5 have about half its error, and DragonNet is level with it. Given
the standard error of the experimental benchmark itself, differences of a few hundred dollars between methods should
not be read as a ranking. On Hillstrom the effect is small relative to the noise of a 1{,}500-row sample. \ours{} is
among the least accurate methods (13th and 14th of sixteen), and with the confounder hidden it is worse than the raw
difference of means (0.034 against 0.029).

On these two real studies \ours{} does not stand out: a few methods are about as accurate or better on Lalonde, and
most are better on Hillstrom.

\subsection{Two benchmarks run once}\label{sec:blind}

Do the conclusions hold on data that played no part in development? Every benchmark above except the dose benchmark had been
scored, at least in part, while the prior was being extended (\cref{sec:setup}). The two in this subsection were constructed after the model was
final, with the protocol fixed in code before any method was run (\cref{app:blind}), and each method was run once.

\paragraph{Wind tunnel.} The second device of Causal Chambers has two fans and sensors for fan speed, motor current,
air pressure and sound. In the experiment we use, the load of the intake fan is set to a fresh random level for each
of 1{,}978 blocks. True-cause and non-cause cases are built as for the light tunnel (\cref{sec:chambers}), with
one draw per case; there is no hidden-confounder kind (\cref{app:blind}). The fan load is a
randomised true cause of each sensor, and each sensor's reading is a non-cause of every other sensor, with the fan
load hidden or in the table (\cref{tab:wt}).

\begin{table}[t]
\centering
\caption{Wind tunnel (run once): absolute error of the estimated average effect, in standard deviations of the
outcome (number of configurations in brackets; one draw each). For each kind of case the first row is the median over
configurations and the row below it the mean. Labels refer to the intervened column. Bold: best in the row.
$^{\dagger}$/$^{\ast}$: significantly better/worse than unlabelled \ours{}, on the median rows only. The non-cause cases are ordered pairs of eight sensors measured on the same blocks, so they are not
independent and the marks overstate the evidence.}\label{tab:wt}
\resizebox{\textwidth}{!}{\begin{tabular}{lrrrrrrrrrrrrrrrr}
\toprule
 & \ours{} & + correct label & + wrong label & \ours{} as S & TabPFN-S & TabPFN-T & GBM-S & X-learner & BART & BCF & DragonNet & Do-PFN & CausalPFN & CausalFM & $\hat\tau{=}0$ & Diff.\ means \\
\midrule
True cause, randomised (8) & 0.125 & 0.069 & 1.606 & 0.029 & 0.022 & 0.032 & 0.029 & 0.015 & \textbf{0.014} & \textbf{0.014} & 0.024 & 0.260 & 0.017 & 0.339 & 1.502 & 0.023 \\
\quad mean & 0.685 & 0.201 & 1.425 & 0.039 & 0.034 & 0.031 & 0.039 & 0.020 & 0.015 & 0.015 & 0.026 & 0.304 & \textbf{0.013} & 0.297 & 1.384 & 0.024 \\
Non-cause, common cause hidden (56) & 0.139 & 0.026$^{\dagger}$ & 1.007$^{\ast}$ & 1.445$^{\ast}$ & 1.409$^{\ast}$ & 1.405$^{\ast}$ & 1.394$^{\ast}$ & 1.422$^{\ast}$ & 1.422$^{\ast}$ & 1.442$^{\ast}$ & 1.384$^{\ast}$ & 0.944$^{\ast}$ & 1.413$^{\ast}$ & 1.134$^{\ast}$ & \textbf{0.000}$^{\dagger}$ & 1.389$^{\ast}$ \\
\quad mean & 0.513 & 0.074 & 0.816 & 1.156 & 1.136 & 1.151 & 1.109 & 1.152 & 1.155 & 1.157 & 1.143 & 0.841 & 1.149 & 0.984 & \textbf{0.000} & 1.156 \\
Non-cause, common cause in the table (56) & 0.041 & 0.001$^{\dagger}$ & 0.109$^{\ast}$ & 0.017 & 0.054$^{\ast}$ & 0.165$^{\ast}$ & 0.007 & 0.086$^{\ast}$ & 0.122$^{\ast}$ & 0.158$^{\ast}$ & 0.169$^{\ast}$ & 0.101$^{\ast}$ & 0.217$^{\ast}$ & 0.118$^{\ast}$ & \textbf{0.000}$^{\dagger}$ & 1.389$^{\ast}$ \\
\quad mean & 0.055 & 0.007 & 0.118 & 0.070 & 0.130 & 0.224 & 0.082 & 0.130 & 0.146 & 0.219 & 0.240 & 0.183 & 0.249 & 0.139 & \textbf{0.000} & 1.156 \\
\bottomrule
\end{tabular}
}
\end{table}

\paragraph{Wind-tunnel results.} The result has two sides, and both follow from the same behaviour. For a non-cause
whose common cause is hidden, every baseline reports most or all of the spurious association (median 0.9--1.4, mean
0.84--1.16 standard deviations); \ours{} reports a median of 0.14 and a mean of 0.51. For the randomised true cause, every baseline except Do-PFN, CausalFM and
the trivial $\hat\tau = 0$ is within about 0.03 of the truth, and \ours{} is not. Its median error is 0.125 and its
mean 0.69, because in some cases it returns almost no effect. The contexts of a true-cause case and of a non-cause
case look alike: each has a binary column strongly associated with the outcome and one unrelated covariate, and
nothing in the table says which case it is. \ours{} answers from its prior over causal structures. That is the right
call when the association is not causal and the wrong one when it is, including here, where the data are a clean
experiment that a difference of means analyses correctly. Used as a plain S-learner, the same weights have an error
of 0.029 on the true causes. Side information resolves most of the ambiguity. With the correct label the error on
true causes is 0.069 (median) and 0.20 (mean), still well above the baselines, and 0.026 on non-causes. With all rows
flagged as experimental it is 0.022%
 on true causes. A wrong label is obeyed, as in
\cref{sec:hints}. When the common cause is in the table, \ours{} (0.041) is among the more accurate methods; apart
from the trivial $\hat\tau = 0$, boosting as an S-learner is best (0.007).

\paragraph{Is the $\doo$-query more than shrinkage?} A model that is unsure whether a column is a cause could simply
shrink the S-learner estimate towards zero. We score the estimate $c\,\hat\tau_S$ for $c \in [0, 1]$, where
$\hat\tau_S$ is the average effect of our weights used as a plain S-learner. The cases are the randomised true causes
and the non-causes with a hidden common cause (means over configurations). The errors of $c\,\hat\tau_S$ over
$c \in [0, 1]$ trace a frontier: no constant shrinkage does better on both kinds of case at once. On the wind tunnel
the $\doo$-query lies on this frontier. Its errors (0.69 on causes, 0.51 on non-causes) are those of $c \approx 0.5$ (0.70 and 0.58), and
its average over the two kinds (0.60) equals the best constant shrinkage (0.59). Here it does not tell causes from
non-causes; it halves the association. On the light tunnel it does tell them apart: it lies below the frontier, where no
constant shrinkage matches it on both kinds of case at once. Its mean errors are 0.08 on causes and 0.63 on non-causes (average 0.35,
against 0.47 for the best constant $c$; means over configurations, not the medians of \cref{tab:chambers}).

\paragraph{RealCause Lalonde.} RealCause \citep{neal2020realcause} fits generative models to the Lalonde data with
the CPS and PSID comparison groups and samples tables with known individual effects. Treated units are 1.1\% (CPS)
and about 7\% (PSID) of the rows. We use the 100 tables and the splits of the CausalPFN benchmark, so its published numbers are
a check of our harness. Our run of CausalPFN gives a mean \pehe{} of 14.38%
 thousand USD
on PSID (published: $14.40 \pm 0.20$) and 8.96%
 on CPS (published: $8.96 \pm 0.02$).

\begin{table}[t]
\centering
\caption{RealCause Lalonde (run once): mean over 100 tables of \pehe{} and of the absolute error of the average
effect on the held-out units, in thousands of USD. ``\ours{} as T'': our weights used as a T-learner. Bold: best in
the row. $^{\dagger}$/$^{\ast}$: significantly better/worse than \ours{}.}\label{tab:realcause}
\resizebox{\textwidth}{!}{\begin{tabular}{lrrrrrrrrrrrrrrrr}
\toprule
 & \ours{} & \ours{} as S & \ours{} as T & TabPFN-S & TabPFN-T & GBM-T & X-learner & DR-learner & Linear DML & BART & BCF & DragonNet & Do-PFN & CausalPFN & $\hat\tau{=}0$ & Diff.\ means \\
\midrule
PSID, \pehe{} & 19.0 & 19.0 & 14.1$^{\dagger}$ & 20.0$^{\ast}$ & 15.3$^{\dagger}$ & 14.0$^{\dagger}$ & 21.3$^{\ast}$ & 22.7$^{\ast}$ & 15.3$^{\dagger}$ & 20.6$^{\ast}$ & 22.7$^{\ast}$ & \textbf{13.9}$^{\dagger}$ & 20.6$^{\ast}$ & 14.4$^{\dagger}$ & 22.7$^{\ast}$ & 18.5$^{\dagger}$ \\
PSID, error of the average effect & 8.63 & 8.48 & 1.66$^{\dagger}$ & 9.62$^{\ast}$ & 3.50$^{\dagger}$ & \textbf{1.10}$^{\dagger}$ & 11.6$^{\ast}$ & 11.2$^{\ast}$ & 3.46$^{\dagger}$ & 11.2$^{\ast}$ & 13.5$^{\ast}$ & 2.02$^{\dagger}$ & 12.2$^{\ast}$ & 2.92$^{\dagger}$ & 13.2$^{\ast}$ & 1.32$^{\dagger}$ \\
CPS, \pehe{} & 10.6 & 10.5$^{\dagger}$ & 8.97$^{\dagger}$ & 10.8$^{\ast}$ & 9.00$^{\dagger}$ & 9.09$^{\dagger}$ & 12.3$^{\ast}$ & 13.0$^{\ast}$ & 9.70$^{\dagger}$ & 12.2$^{\ast}$ & 12.9$^{\ast}$ & \textbf{8.89}$^{\dagger}$ & 12.0$^{\ast}$ & 8.96$^{\dagger}$ & 12.9$^{\ast}$ & 11.2$^{\ast}$ \\
CPS, error of the average effect & 4.06 & 3.49$^{\dagger}$ & 1.21$^{\dagger}$ & 4.38$^{\ast}$ & 1.25$^{\dagger}$ & 1.80$^{\dagger}$ & 6.11$^{\ast}$ & 6.91$^{\ast}$ & 2.40$^{\dagger}$ & 6.36$^{\ast}$ & 7.24$^{\ast}$ & \textbf{0.75}$^{\dagger}$ & 6.19$^{\ast}$ & 0.99$^{\dagger}$ & 7.02$^{\ast}$ & 2.89$^{\dagger}$ \\
\bottomrule
\end{tabular}
}
\end{table}

\paragraph{RealCause results.} \Cref{tab:realcause} is unfavourable for \ours{}. Its $\doo$-query is slightly better
than the TabPFN-3.5 S-learner and behaves like one. Its \pehe{} is within 0.15 thousand USD of the same weights used
as an S-learner (which is significantly better on CPS), and both are far behind every estimator that models the two
arms separately. DragonNet, T-learners on TabPFN-3.5, on boosting and on our own weights, and CausalPFN have a
\pehe{} of 8.9--9.1 thousand USD on CPS and 13.9--15.3 on PSID, where \ours{} has 10.6 and 19.0. DragonNet, with one
outcome head per arm, is the most accurate on both. The estimators that treat the treatment as a covariate or rely on
the propensity (BART, Bayesian causal forests, the X- and DR-learners, Do-PFN) are behind \ours{}. For the average
effect on PSID even the raw difference of the arm means is closer (1.3 against 8.6). With one treated unit among
fifteen to ninety, a model that takes the treatment as one input among nine shrinks the effect towards zero. Our prior
contains small treated groups (minority arm down to 2\% in the hard-study regime, \cref{sec:method}), though not as
small as the 1.1\% of CPS, and training on them did not remove the shrinkage.
This agrees with the original Lalonde sample (\cref{sec:rct}) and marks the regime in which \ours{} should not be
used as it is: small treated groups with effects that are large relative to the outcome scale.

On data built after the model was final, \ours{} reports smaller spurious effects for non-causes than every
non-trivial baseline, but only because it shrinks all effects: it shrinks real effects of randomised causes too, and with few
treated units it behaves like an S-learner.

\subsection{Ablations}\label{sec:ablations}

Which ingredients of training matter for the results above? Each ablation is an arm of training without one
ingredient (the ingredients are described in \cref{sec:method}). The arm without warm start trains from random
weights. Every other arm leaves the main run at a saved checkpoint and continues \emph{without} its ingredient on the
same learning-rate schedule and six GPUs, up to a step where the main run has a checkpoint. The arm and the main run
are then compared on the same cases (\cref{tab:abl}). The arms end at different points of training because the
ingredients were introduced at different points. Every arm was run twice from the same starting checkpoint with
different seeds (data order and generator draws); the main run exists once. Two runs of the same arm differ by
0.03--0.13 in median \pehe{} on several families, as much as many differences between an arm and the main run. We
therefore read only those differences that are significant in both runs after correction over the whole table. The
queries in this table include the unit's own treatment (\cref{sec:setup}).

\begin{table}[t]
\centering\small
\caption{Ablations: median \pehe{} (in standard deviations of the outcome) with the ingredient (main run) / without it
(first run of the arm) / without it (second run, other seed), at the step where the arm ends (percentage of the
training budget in brackets); 30 studies per Do-PFN family; queries include the unit's own treatment. $^{\ast}$: the
arm without the ingredient is significantly worse, $^{\dagger}$: significantly better (paired Wilcoxon,
Holm-corrected over both runs of all arms). The lower rows have no test and, except the light tunnel and the hard
studies, only the first run: hard studies of our own prior without any effect (median \pehe{}, 42 cases), light
tunnel (mean absolute error of the average effect over 22 configurations, 44 draws), OpenML (mean pinball loss).}\label{tab:abl}
\resizebox{\textwidth}{!}{\begin{tabular}{lcccc}
\toprule
 & Warm start & Column labels & Near-determ. & Study worlds \\
 & (step 40k, 4\%) & (100k, 10\%) & worlds (320k, 32\%) & (620k, 62\%) \\
\midrule
Back-door & 0.352 / 0.417 / 0.389 & 0.287 / 0.253 / 0.290 & 0.164 / 0.215$^{\ast}$ / 0.187 & 0.088 / 0.137$^{\ast}$ / 0.133$^{\ast}$ \\
Front-door & 0.409 / 0.524 / 0.444 & 0.390 / 0.381 / 0.402 & 0.230 / 0.278$^{\ast}$ / 0.266 & 0.136 / 0.207$^{\ast}$ / 0.170 \\
Obs.\ confounder & 0.269 / 0.705$^{\ast}$ / 0.577$^{\ast}$ & 0.264 / 0.230 / 0.270 & 0.230 / 0.208 / 0.229 & 0.122 / 0.168 / 0.200 \\
Obs.\ confounder (small) & 0.333 / 0.581$^{\ast}$ / 0.492$^{\ast}$ & 0.321 / 0.310 / 0.380 & 0.160 / 0.242 / 0.191 & 0.125 / 0.139 / 0.149 \\
Mediator + confounder & 0.413 / 0.525 / 0.512 & 0.419 / 0.377 / 0.362 & 0.263 / 0.422 / 0.335 & 0.190 / 0.256 / 0.241 \\
Unobs.\ confounder & 0.504 / 0.499 / 0.569 & 0.495 / 0.532 / 0.499 & 0.458 / 0.464 / 0.445 & 0.481 / 0.454 / 0.404 \\
Obs.\ mediator & 0.234 / 0.167 / 0.214 & 0.199 / 0.159$^{\dagger}$ / 0.147 & 0.157 / 0.157 / 0.149 & 0.119 / 0.144 / 0.152 \\
Common effect & 0.062 / 0.192$^{\ast}$ / 0.195$^{\ast}$ & 0.088 / 0.072$^{\dagger}$ / 0.070 & 0.062 / 0.065 / 0.054 & 0.030 / 0.060$^{\ast}$ / 0.062$^{\ast}$ \\
IHDP (10 repl.) & 0.155 / 0.313 / 0.341 & 0.145 / 0.138 / 0.152 & 0.149 / 0.137 / 0.136 & 0.135 / 0.132 / 0.146 \\
ACIC 2016 (10) & 0.247 / 0.504 / 0.476 & 0.167 / 0.172 / 0.195 & 0.165 / 0.163 / 0.147 & 0.121 / 0.139 / 0.129 \\
 
\midrule
Own prior, hard studies without effect & 0.217 / 0.192 / 0.125 & 0.230 / 0.205 / 0.214 & 0.163 / 0.195 / 0.134 & 0.111 / 0.192 / 0.196 \\
Light tunnel, non-cause & 0.906 / 0.521 / 0.769 & 0.702 / 0.817 / 0.425 & 0.635 / 0.857 / 0.779 & 0.656 / 0.582 / 0.629 \\
\quad with label ``not a cause'' & -- & 0.067 / 0.817 / 0.425 & -- & -- \\
\midrule
OpenML pinball loss & 0.1058 / 0.1435 & 0.1067 / 0.1056 & 0.1057 / 0.1064 & 0.1048 / 0.1065 \\
\bottomrule
\end{tabular}}
\end{table}

\paragraph{Warm start (an early-training comparison).} Trained from random weights, with the same architecture and
prior, the model is far behind after 40{,}000 steps on ordinary prediction (pinball loss on OpenML 36\% higher than
the warm-started run at the same step). It is also far behind on the effect benchmarks that rest on ordinary
prediction: \pehe{} on ACIC and IHDP doubles in both runs, and the arm is significantly worse in both runs on three
Do-PFN families: both observed-confounder families and the common-effect family (\cref{tab:abl}). The arm is not a
clean control. It used the higher learning rate for all weights and, like the early control of \cref{sec:plain}, it
saw about three quarters of the tasks. On benchmarks where the answer hinges on the $\doo$-query the
model from scratch is about as good at this stage: observed-mediator family 0.17 and 0.21 against 0.23, light-tunnel
non-causes 0.52 and 0.77 against 0.91, unobserved-confounder family 0.50 and 0.57 against 0.50. The first run's
advantage there was partly run-to-run variation. The comparison says nothing about where training from scratch would
end with the full budget.

\paragraph{Study worlds.} Without them the model is worse on seven of the eight Do-PFN families in both runs, and
significantly so in both on the back-door and common-effect families (0.088 against 0.137 and 0.133; 0.030 against
0.060 and 0.062). On the 240 held-out studies drawn from the study worlds (\cref{app:tables}; not in \cref{tab:abl}) the
arm is significantly worse in both runs (median \pehe{} 0.207 against 0.247 and 0.254, $p<10^{-11}$). On the 45 of
these with a treated group under 10\% the error doubles (0.180 against 0.350, first run). Since the study worlds contain near-deterministic treatment assignment, this ingredient is also what aligns
our prior with the low-overlap studies of \cref{tab:overlap}.

\paragraph{Near-deterministic worlds.} They were introduced to repair ordinary prediction on almost noise-free tables,
and they do that only modestly: average OpenML metrics are unchanged, and on the four tables that motivated them the
loss falls by 3--30\%. The first run without them was significantly worse on the back-door and front-door families.
The second run lies between it and the main run and is not significantly worse anywhere, so we do not claim an effect
on causal accuracy.

\paragraph{Column labels.} Without the label input the model cannot use the information. On light-tunnel non-causes
the two runs of the arm reach 0.817 and 0.425 with or without the label, while the main model reaches 0.067 with it.
Fifty thousand steps after the input was introduced, the main model is worse on unlabelled queries in two families
(observed-mediator and common-effect). The difference has the same direction in both runs but is significant only in
the first after correction; whether that cost persists is not measured. On the light tunnel without labels the two
runs of the arm differ more (0.817 against 0.425) than the arm and the main run, so that row carries no comparison.

\paragraph{Not ablated.} The prior change at step 48{,}000 and the hard-study regime of the last 30\% of training
have no arm. A further 20{,}000 steps with a larger share of null- and constant-effect studies did not reduce the
error on null effects (\cref{app:probe}).

Only the warm start and the study worlds have effects that are significant in both seeds; the label input is needed
to use labels, and we claim no effect of the near-deterministic worlds on causal accuracy.

\section{Limitations}\label{sec:limits}

\paragraph{Where the model does not help.} When overlap holds and all drivers of the treatment are measured, the
TabPFN-3.5 S-learner is as good as \ours{} on ACIC, IHDP and the common-effect family of the Do-PFN studies, and
better on continuous doses and, nominally, on the average effect on ACIC (\cref{sec:cate,sec:dose}). Do-PFN is more
accurate on its own generator (\cref{sec:cate}). On true causes in the two physical systems \ours{} shrinks the effect
unless told that the data are experimental or that the column is a cause (\cref{sec:chambers,sec:hints}). On the wind
tunnel, which was run once, it sometimes returns almost no effect for a randomised cause, and its default answer is
no better than shrinking the S-learner estimate halfway to zero (\cref{sec:blind}). With small treated groups it
behaves like an S-learner: on the RealCause Lalonde tables, T-learners, DragonNet and CausalPFN have a \pehe{}
14--27\% lower and an error of the average effect several times lower (\cref{sec:blind}). On the original Lalonde
sample, CausalPFN and a T-learner are twice as accurate, and on Hillstrom \ours{} is among the least accurate methods
(\cref{sec:rct}).

\paragraph{Reach of the main result.} The gain on the Do-PFN studies was obtained with a prior designed while that
benchmark was being inspected, and should be read as such. On held-out studies from our own prior \ours{} is only
slightly better than the TabPFN-3.5 S-learner, and on those without an effect its error is about twice that of the
S-learner (\cref{app:tables}). A short fine-tuning probe did not change this (\cref{app:probe}).

\paragraph{Side information.} The experimental-row flag does not make \ours{} better than simple estimators that are
given the same flag; with 30 rows it is nominally worse than some of them, and on Lalonde flagged experimental
controls made it worse (\cref{sec:fusion}). Column labels are followed even when they are wrong, so they are an
assumption the user imposes, not evidence the model weighs. We tested labels only on the intervened column
(\cref{sec:hints}).

\paragraph{Identification and uncertainty.} The model returns an approximation to the posterior predictive under its
prior (\cref{sec:method}). When the effect is not identified by the table, the answer depends on the prior: it is a
guess from the prior, and the guess is not flagged as one. On the unobserved-confounder family the trivial estimate
$\hat\tau = 0$ is as accurate as \ours{} (\cref{sec:cate}). The predictive distribution is for the outcome and mixes
outcome noise with uncertainty about the causal model; the model gives no interval for an effect. Coverage is close
to nominal on average over synthetic studies (\cref{sec:dist}) but ranges from 0.46 to 0.92 on the light tunnel
(\cref{sec:chambers}).

\paragraph{What the new inputs add.} Used as a plain S-learner, without the new inputs, the final weights match the
$\doo$-query on four of the eight Do-PFN families and beat it on two, and are within 0.005 of it on IHDP and ACIC
(\cref{sec:source}). How the weights gained is less certain. The late control, trained on prediction tasks only with
the study worlds included, recovers part of that gain, not all of it, and none of the gain of the $\doo$-query. The
controls attribute half (at 4\% of training) to two thirds (at 62\%) of
the loss in ordinary prediction to the shift of prior (\cref{sec:plain,sec:source}). Each control is a single run,
and controls exist only at these two points of training.

\paragraph{Blindness of the evaluation.} Apart from the two benchmarks of \cref{sec:blind}, none was blind in the
strict sense. The prior was extended four times during training, each time after looking at results on the light
tunnel, OpenML tables, IHDP or Lalonde, and all benchmarks except the dose benchmark were scored at intermediate
checkpoints (\cref{app:timeline}). Seventy of the hundred studies of each Do-PFN family and the hundred IHDP
replications were first scored on the final model; ten IHDP replications from another release were scored during
development. The light-tunnel experiments of the binary benchmark were
inspected during development. The hidden-confounder cases of the light tunnel were rebuilt after we found that their
first version used a truth that was not unconfounded (\cref{app:blind}).

\paragraph{Scope of the evaluation.} Interventions on more than two columns, on categorical columns with several
levels, on classification outcomes, and counterfactual queries (factual outcome given) are trained but not
benchmarked. Repetitions on Lalonde and splits on ACIC share data. The training settings of one baseline (DragonNet)
were chosen on three IHDP tables because the library defaults failed (\cref{app:baselines}). Competitors were run with
public code and weights; only for Do-PFN did we change the input convention (standardised outcome), because it
mattered (\cref{sec:cate}).

\paragraph{Training runs.} The main model was trained once, so its run-to-run variation is not measured. Each
ablation arm was trained twice with different seeds from the same checkpoint, and the arms are compared at 4--62\% of
the training budget. Two runs of the same arm differ by up to 0.13 in median \pehe{} on single families (below 0.03 on
most, 0.03--0.09 on about a third). Only the effects of the warm start and of the study worlds survive in both runs;
the effects of the near-deterministic worlds and of the label input on unlabelled queries are within that variation
(\cref{sec:ablations}).

\paragraph{Licence.} The weights derive from TabPFN-3.5 and are distributed under its non-commercial licence
(TABPFN-3.5 License v1.0); they may not be used commercially or offered as a hosted service without a licence from
Prior Labs. The code is released under the Apache License 2.0.

\section{Conclusion}

We asked what interventional training adds to a tabular foundation model. We trained TabPFN-3.5 through
zero-initialised inputs on a prior with paired factual and intervened units. The result loses about 4\% in pinball
loss on ordinary prediction. It becomes a markedly better effect estimator on the synthetic studies of the Do-PFN
generator, most of all where overlap fails and the effect has to be extrapolated, but only slightly better on held-out
studies of its own prior. Most of that improvement is in the weights rather than in the new query. One
prediction-only control suggests that part of it comes from seeing study worlds at all and that the rest needs
interventional training tasks, a split that a single run cannot establish. The query matters where the table cannot
tell a cause from a non-cause. There it answers from its prior: it is usefully sceptical about spurious associations
and, for the same reason, wrong about real effects in data it was not told are experimental. Side information, that
is, which rows are experimental and what is known about a column, changes the answer more than anything else we
varied (under hidden confounding, 150 flagged rows cut the error from 0.46 to 0.13, against 0.37 unflagged). Yet a simple estimator given the
same information does as well or better. For practice this suggests spending effort on telling models what is known
about the data. For research on causal foundation models it suggests that benchmarks should report overlap, include
trivial and informed reference estimators, test over independent units, and check that competitors are run within
the range they were built for.

\bibliographystyle{plainnat}
\bibliography{refs}

\appendix
\section{Training timeline}\label{app:timeline}

This appendix lists every change made to the prior, the inputs and the hardware during the main training run, and
says which benchmarks were seen before the model was final. The training description of \cref{sec:method}, the account
of what was seen during development in \cref{sec:setup} and the evaluation limits in \cref{sec:limits} rely on it.

The main run was not a single schedule on a fixed prior. \Cref{tab:timeline} lists every change. ``Base prior'' in the
table is the prior before any of these changes. The learning-rate schedule (cosine over one million steps) was never
restarted. The checkpoints just before the changes at 50{,}000, 234{,}000 and 482{,}000 were saved. Each is the
starting point of one ablation arm, a run that leaves the main run there and continues without one ingredient
(\cref{sec:ablations}).

\begin{table}[h]
\centering\small
\caption{Changes during the main training run.}\label{tab:timeline}
\begin{tabular}{rp{0.78\textwidth}}
\toprule
From step & Change \\
\midrule
0 & TabPFN-3.5 with the zero-initialised inputs of \cref{sec:method}; base prior; 8 GPUs. \\
48{,}000 & Prior: interventions far outside the observed range of the column; more interventions on columns that are
          associated with the outcome without causing it. \\
50{,}000 & Column-label input switched on (labels in 35\% of tasks), on a branch that became the main run at step
          54{,}000. \\
54{,}000 & 6 GPUs from here on (at times 4). \\
234{,}000 & Prior: near-deterministic worlds, 14\% of tasks. \\
482{,}000 & Prior: study worlds, 10\% of tasks. \\
700{,}000 & Prior: half of the study worlds drawn from the hard regime (small treated group, strong selection, point
           mass in the outcome); share of null-effect studies 12\% $\to$ 25\%, constant-effect studies 30\% $\to$ 45\%. \\
1{,}000{,}000 & End. \\
\bottomrule
\end{tabular}
\end{table}

Each change of the prior followed a look at results. The change at 48{,}000 followed an inspection of the
light-tunnel experiments used in \cref{sec:chambers}. The change that added near-deterministic worlds followed the finding that real OpenML
tables have near-deterministic targets far more often than the base prior produced them (\cref{sec:method}). The
changes at 482{,}000 and 700{,}000 were motivated by weak intermediate results on IHDP and Lalonde, and were designed on
held-out studies from our own prior.

The first 30 studies of each Do-PFN family, ten IHDP replications from another release, ACIC, the light tunnel, Lalonde and Hillstrom
were all scored at intermediate checkpoints. The ingredients were chosen by reasoning about the shape of such data, and
no hyperparameter was tuned on these scores. Choosing ingredients after seeing scores is still a form of tuning, so
none of these benchmarks is blind. Studies 31--100 of each Do-PFN family and the 100-replication IHDP set were first
scored on the final model. The dose benchmark (\cref{sec:dose}), the distributional scores (\cref{sec:dist}) and the
reference estimators of \cref{sec:fusion} were added after training. The wind tunnel and RealCause Lalonde
were added after the model was final (\cref{app:blind}).

\section{The prior}\label{app:prior}

This appendix describes the training prior in more detail than the overview in \cref{sec:method}, which relies on
it. A task is generated in four stages: world, graph, mechanisms and noise, and task. All choices are random, with the
weights given in the released code.

\paragraph{World.} One of 18 archetypes sets the overall character: mixed (20\% of tasks), linear Gaussian, linear
non-Gaussian, smooth additive noise, discrete Bayesian network, tree-based, Gaussian-process, physical formulas,
factor model, generalised linear, canonical motif, sparse with irrelevant columns, regime switching, timeline,
experiment-rich context, rare event, ordinal, and redundant columns. The near-deterministic and study worlds of
\cref{sec:method} are additional archetypes with the shares stated there.

\paragraph{Graph.} The graph is a directed acyclic graph from 14 random families (Erd\H{o}s--R\'enyi, scale-free with
preferential in- or out-attachment, layered, tree, stochastic block, logistic, factor, geometric, sparse, union,
banded, star, hierarchical factor). Alternatively it is one of twelve canonical motifs embedded among further random
nodes: confounded, back-door, instrument, front-door, mediation, chain, collider, M-bias, anti-causal, null effect with
confounding, butterfly and proxy. Some nodes are hidden. For every edge the generator tests that the child actually
responds to the parent. The ancestor relation used for the column labels is computed on the edges that pass, so the
labels are exact.

\paragraph{Mechanisms and noise.} Each node is a function of its parents drawn from 20 families (linear, multilayer
perceptron, random Fourier features, random forest, polynomial, generalised additive, gated, aggregate, prototype,
periodic, piecewise linear, conditional probability table, arithmetic expression, copy, group-wise, multiplexer,
composite, basis expansion, rational, rank) with 23 activation functions. Noise comes from 18 distributions (normal,
Laplace, Student, uniform, logistic, gamma, log-normal, bimodal, discrete, exponential, contaminated normal, beta,
triangular, Cauchy, Poisson, three-component mixture, skew normal, Weibull). It enters additively,
heteroscedastically, multiplicatively, through the inputs or through a post-nonlinearity. Outputs may be quantised,
clipped, zero-inflated, or turned into counts, categories or cycles.

\paragraph{Task.} One node becomes the outcome (regression, or classification with up to 30 classes), and a subset of
the others become the visible columns. A task is rejected if the outcome is unrelated to the visible columns or not
predictable. Queries follow one of four designs: no intervention (12\%), a different intervention per row (35\%), a
fixed set of interventions applied to all rows (33\%), or a sweep of one column over a grid (20\%). An intervention
sets one or more columns to values drawn from the column's range or, after step 48{,}000, also far outside it. A
unit is a draw of all exogenous noise. Its factual row and its row and outcome under the intervention are computed
from the same draw. The view of each query row shown to the model, and the share of tasks with column labels, are
randomised as stated in \cref{sec:method}. The context may contain rows generated under intervention, with the
assigned cells flagged. It is optionally subject to selection, covariate shift between context and queries,
measurement error and missing values. The loss is the negative log-likelihood of the query outcomes under the model's
discretised output distribution (regression) or class probabilities (classification). It is averaged over the query
rows and over the tasks of a batch.

\section{Estimands by benchmark}\label{app:estimands}

This appendix states, for each benchmark, what a method receives for a query unit and what its estimate is scored
against (\cref{tab:estimands}). \Cref{sec:method,sec:setup} rely on it. \pehe{} and the absolute error of the average
effect (``error of its mean'' in \cref{tab:estimands}) are defined in \cref{sec:setup}, with their units.

\begin{table}[h]
\centering\small
\caption{What the query contains and what the estimate is compared with. ``Covariates'' are the pre-treatment columns
of the query unit; no method receives the unit's own treatment unless stated.}\label{tab:estimands}
\begin{tabular}{p{0.17\textwidth}p{0.26\textwidth}p{0.47\textwidth}}
\toprule
Benchmark & Query & Truth and score \\
\midrule
Do-PFN studies & covariates of held-out units & individual effect $Y_i(1) - Y_i(0)$ from the generator (same noise in
both worlds); \pehe{} and error of its mean \\
IHDP & covariates of the 75 held-out units & noiseless $\mu_1(x) - \mu_0(x)$; \pehe{} and error of its mean \\
ACIC 2016 & covariates of 500 held-out units & noiseless $\mu_1(x) - \mu_0(x)$; \pehe{} and error of its mean \\
Light tunnel, binary & covariates of 300 held-out rows & scalar average effect known from the device; absolute error
of the mean estimated effect \\
Wind tunnel, binary & covariates of 300 held-out blocks & as for the light tunnel \\
RealCause Lalonde & covariates of the held-out 10\% of each table & individual effect $Y_i(1) - Y_i(0)$ sampled by the
RealCause model; \pehe{} and error of its mean, in USD \\
Light tunnel, continuous & rows of a real experiment, with $\doo(X = \text{value})$ & the measured outcome of that
row; RMSE and interval coverage \\
Lalonde & covariates of the 185 treated units (also in the context) & effect on the treated from the experiment;
absolute error of the mean estimated effect \\
Hillstrom & covariates of 300 held-out customers & average effect from the experiment; absolute error of the mean
estimated effect \\
Doses & covariates of 300 fresh units, two dose values each & $\mathbb{E}[Y(v) \mid x]$ from the equations; level and
contrast error \\
Distribution (\cref{sec:dist}) & covariates and own treatment of held-out units, with the intervention each received &
outcome realised under that intervention; pinball loss and coverage \\
\bottomrule
\end{tabular}
\end{table}

For a binary treatment every method returns $\hat\tau(x) = \hat\mu_1(x) - \hat\mu_0(x)$ for each query unit, where
$\hat\mu_a(x)$ is the predicted mean outcome with the treatment set to $a$; $\mu_1(x) - \mu_0(x)$ in
\cref{tab:estimands} is the corresponding true difference. \ours{} obtains it from two $\doo$-queries, one with the
treatment set to each arm, and takes the mean of each predicted outcome distribution. The S- and T-learners obtain it
from their outcome models (\cref{app:baselines}), and the effect estimators return it directly. Unless stated
otherwise, \ours{} is asked the population query of \cref{eq:query} (\cref{sec:setup}). Where a query includes the
unit's own treatment, the text says so (\cref{sec:dist,sec:ablations} and \cref{app:tables}). In the Do-PFN studies the truth is an individual effect, which no method can
recover beyond its conditional mean. The same irreducible part therefore enters every method's \pehe{}.

\section{Baseline settings}\label{app:baselines}

This appendix gives, for every method listed in \cref{sec:setup}, the inputs it receives and the configuration used.
All comparisons from \cref{sec:cate} on rely on it. The baselines are not tuned, with one exception: the training
settings of DragonNet were chosen on test data, for the reason given in its paragraph below.

\paragraph{Common inputs.} Every method receives the same context rows and, for each query unit, the same covariates
(\cref{tab:estimands}). Side information, that is which rows are experimental and what is known about a column, is
withheld from every method except where \cref{sec:chambers} (continuous form), \cref{sec:fusion}, \cref{sec:hints} and
\cref{sec:blind} state otherwise. Binary outcomes (Hillstrom) are
treated as regression targets by all methods. S- and T-learners are as defined in \cref{sec:query-use}; a T-learner
fits each arm's model on the rows of that arm. Two trivial references need no model: an estimated effect of zero
for every unit, and the difference of the arm means in the context (``Diff.\ means'' in the tables).

\paragraph{\ours{} and TabPFN-3.5.} The method labelled \ours{} is the final checkpoint queried with the
$\doo$-query (\cref{app:estimands}). ``\ours{} as S'' and TabPFN-S are defined in \cref{sec:query-use}.
``\ours{} as T'' uses the same weights as a plain predictor in a T-learner; TabPFN-T is the T-learner on the unmodified
TabPFN-3.5 network. Both networks use the forward passes of \cref{sec:query-use}. On RealCause Lalonde both networks subsample long contexts
(\cref{app:blind}).

\paragraph{Gradient boosting (GBM-S, GBM-T).} We use histogram gradient boosting from scikit-learn with 300 iterations,
learning rate 0.06 and early stopping, without tuning. GBM-S is an S-learner on the table with the treatment column;
GBM-T is a T-learner with two models. The T-learner is skipped when an arm has fewer than five rows.

\paragraph{Classical estimators.} We use EconML 0.17.1 with default settings unless stated. The X-learner is
\texttt{XLearner}. The DR-learner is \texttt{DRLearner} with the propensity clipped at 0.01. The causal forest is
\texttt{CausalForestDML} with 400 trees and the binary treatment modelled with a classifier. Linear DML is
\texttt{LinearDML}. The last three use three-fold cross-fitting. All four use the boosting models above as nuisance
models. Missing values are imputed by the column median, and constant columns are removed. Cases with fewer than six
rows in an arm are skipped (24 of the 800 Do-PFN studies). On the dose benchmark the two DML estimators are used with a
continuous treatment; they model the effect as linear in the dose and give contrasts only (\cref{sec:dose}). Without experimental
rows the only other baselines on the dose benchmark are TabPFN-S and GBM-S (\cref{tab:dose}); with them, the
reference estimators of \cref{sec:fusion} are added.

\paragraph{Bayesian tree ensembles.} BART takes the treatment as one more covariate, the estimator of
\citet{hill2011bart}. BCF denotes Bayesian causal forests \citep{hahn2020bcf}. Both come from the \texttt{stochtree}
package \citep{stochtree} and run ten grow-from-root warm-start sweeps followed by 200 retained MCMC draws, with
library defaults otherwise. For BCF the propensity is estimated by the library and passed to the prognostic forest.

\paragraph{DragonNet.} We use DragonNet \citep{shi2019dragonnet} in the PyTorch implementation of CATENets
\citep{curth2021catenets}. The network has three shared layers of 200 units and two heads of two layers of 100 units.
Covariates and outcome are standardised with statistics computed on the context. The library's default training
settings (batch normalisation, learning rate $10^{-4}$, patience 10) stop after about eighty epochs and return a
nearly constant effect. On three IHDP tables they give a \pehe{} of 1.2--2.0 standard deviations, where BART has 0.24.
We therefore use the settings of the original paper: no batch normalisation, $L_2$ penalty 0.01, Adam with learning
rate $10^{-3}$, batches of 64, and early stopping with patience 40 on a 20\% validation split. These settings give 0.26
on the same tables. This choice was made on test data and favours the baseline. On tables with a few per cent of
treated units, a batch without any treated unit makes the library's loss undefined. The fit is then repeated with
batches that hold 20 units of the smaller arm in expectation.

\paragraph{Amortised estimators.} Do-PFN, CausalPFN (package version 0.1.5) and CausalFM (public checkpoint for
back-door CATE) run with the authors' code, weights and default settings, on CPU. They take one binary treatment, so
they are not run on the dose benchmark. Do-PFN receives a standardised outcome (\cref{sec:cate}); standardising the
covariates as well changes nothing. CausalFM receives standardised covariates and outcome as in its example, with
statistics computed on the context. CausalPFN receives the inputs in the convention of its code, without any change by
us. CausalPFN fails on one of the 800 studies (a context with a single arm). CausalFM's released model is for back-door
adjustment and was trained on sequences of about a thousand rows. We nevertheless run it on all families and on
contexts of up to 1{,}500 rows, which is outside that range.

\paragraph{Reference estimators with side information.} These are used only in \cref{sec:fusion}, with TabPFN-S and
GBM-S as the S-learners. An S-learner with a flag column receives an additional 0/1 column ``row is experimental'' and
is queried with that column set to one. An S-learner on the experimental rows is fitted on those rows only, and the
difference of means is taken over those rows only (on Lalonde, where only controls are experimental, the treated arm is
taken from all treated units). Experimental grounding \citep{kallus2018grounding} combines both kinds of rows. A boosting T-learner on the
observational rows gives $\omega(x)$. On the experimental rows the inverse-propensity transformed outcome is computed,
with the propensity set to the share of treated among them. After subtracting $\omega$, it is regressed on the
covariates by ridge regression. The estimate is $\omega$ plus this correction.

\paragraph{Inference cost.} \ours{} is TabPFN-3.5 with a few added inputs and costs the same. On one H200 GPU it takes
about a second for an IHDP replication (two passes, both treatment values). The classical estimators take 0.2--0.7
seconds on a CPU core. The amortised competitors were run on CPU: about a second per IHDP replication for Do-PFN with a
standardised outcome, tens of seconds for CausalPFN and CausalFM. Their timings are therefore not comparable.

\section{Design choices tried in short runs}\label{app:design}

This appendix reports the short runs that fixed the architecture and the learning rate of the pretrained weights
before the main run. The architecture description in \cref{sec:method} relies on it. We compared variants for
4{,}000 steps each on one GPU (4{,}000--5{,}000 for the model from random weights, a smaller model than the
warm-start ablation arm of \cref{sec:ablations}, which uses the full architecture), on a common validation set from
the base prior (\cref{tab:design}). ``Extension'' is TabPFN-3.5 with the zero-initialised inputs of \cref{sec:method};
the structure module and the effect head are the two dropped components described there. ``Base lr'' is the peak
learning rate of the pretrained weights.

The warm start matters most: the model from random weights is far behind every fine-tuned variant on the regression
tasks and somewhat behind them on classification.
The structure module and the effect head gave no meaningful improvement of the interventional loss. Freezing the
pretrained weights was clearly worse than fine-tuning them with a small learning rate. The main run uses a base
learning rate of $10^{-5}$, between the two values tried here, as a compromise between the interventional loss and the
loss on ordinary prediction.

\begin{table}[h]
\centering\small
\caption{Validation negative log-likelihood after the short runs (lower is better). ``With effect'' / ``no effect'':
interventions on a column that does / does not functionally influence the outcome.}\label{tab:design}
\resizebox{\textwidth}{!}{\begin{tabular}{lrrrr}
\toprule
 & \multicolumn{3}{c}{Regression} & Classification \\
\cmidrule(lr){2-4}
 & plain & with effect & no effect & with effect \\
\midrule
TabPFN-3.5 untrained (naive what-if) & $-0.612$ & $0.103$ & $-0.226$ & $0.887$ \\
Extension, base lr $2\cdot10^{-5}$ & $-0.650$ & $-0.186$ & $-0.375$ & $0.718$ \\
\quad + structure module & $-0.646$ & $-0.195$ & $-0.375$ & $0.716$ \\
\quad + effect head & $-0.642$ & $-0.171$ & $-0.368$ & $0.717$ \\
\quad + both & $-0.642$ & $-0.176$ & $-0.363$ & $0.717$ \\
Extension, base lr $5\cdot10^{-6}$ & $-0.646$ & $-0.156$ & $-0.350$ & $0.732$ \\
Frozen TabPFN-3.5 + structure module + effect head & $-0.615$ & $-0.061$ & $-0.280$ & $0.754$ \\
28M-parameter model from random weights & $0.49$ to $0.59$ & $0.76$ to $0.84$ & $0.37$ to $0.45$ & $0.81$ \\
\bottomrule
\end{tabular}}
\end{table}

\section{The dose benchmark}\label{app:dose}

This appendix gives the structural equations of the dose benchmark. \Cref{sec:dose} and the dose results of
\cref{sec:fusion} rely on it. Each world has $d \in \{3,\dots,8\}$ correlated standard-normal covariates $x$ and a hidden standard-normal $u$
independent of $x$. With $w, w_g$ random unit vectors, $a \sim U(0.3, 0.7)$ and $c = 0$ (observed case) or
$c \sim U(0.4, 0.6)$ (hidden case),
\begin{align*}
  t &= a\,\tilde{x}_w + c\,u + \sqrt{1 - a^2 - c^2}\;\varepsilon_t, \\
  y &= b\,\bigl(1 + h \tanh x_1\bigr)\,\phi(t) + x^\top w_g + k_g \tanh(x_i x_j) + k\,u + \sigma\,\varepsilon_y ,
\end{align*}
where $\tilde{x}_w$ is the standardised projection $x^\top w$, $|b| \sim U(0.5, 1.5)$, $h$ is zero or $U(0.2, 0.8)$,
$\sigma \sim U(0.2, 0.6)$, $k_g \sim U(0, 1)$, $(i, j)$ is a random pair of distinct covariates,
$|k| \sim U(0.5, 1.2)$ in the hidden case and $\phi$ is one of five shapes: linear,
quadratic, saturating, step and hump (an optimal dose). When $h$ is not zero, the first covariate modifies the effect of the dose. The
joint benchmark has two doses of this form and an interaction $\pm U(0.3, 0.8) \tanh(t_1)\tanh(t_2)$. Experimental
rows, used only in \cref{sec:fusion}, draw the dose from a standard normal independently of everything. Contexts have
500--1{,}500 rows. Queries are 300 fresh units with two independent dose draws each, clipped to $[-2, 2]$. The truth
$\mathbb{E}[Y(v) \mid x]$ follows from the equations because $u$ and the noise have mean zero. The level error compares
the predicted mean outcome at a dose with this truth; the contrast error compares the predicted difference between the
two doses of a unit with the true difference. The three hidden-confounder sets (without experimental rows and with the
two numbers of added rows in \cref{fig:exp}) share worlds, observational rows and queries. We wrote the benchmark after
training, and it is small. It is a check of the interface, not a standard.

\section{Fine-tuning probe on null effects}\label{app:probe}

This appendix reports a short continuation of training aimed at the weakness on studies without an effect: on
held-out studies of our own prior, \ours{} has about twice the error of the TabPFN-3.5 S-learner there
(\cref{app:tables}). The limitations in \cref{sec:limits} and the list of unablated changes in \cref{sec:ablations} rely on it. To test whether
the weakness can be trained away cheaply, we continued the final checkpoint for 20{,}000 steps with more null-effect
(25\% $\to$ 45\%) and constant-effect (45\% $\to$ 60\%) study worlds. One variant used the final learning rate, the
other a rate four to five times higher.

Neither variant removed the weakness. On held-out hard studies of our own prior, the median \pehe{} on null-effect
studies went from 0.056 to 0.056 and 0.054 respectively; the TabPFN-3.5 S-learner has 0.028. No benchmark improved
consistently across the two variants and the two checkpoints saved in each. The mean error on light-tunnel non-causes
moved from 0.63 to 0.57 and 0.55, and that on the back-door family (30 studies, as in \cref{sec:ablations}) from 0.073 to 0.078 and 0.083. The higher rate made
the common-effect family significantly worse (0.028 to 0.032). OpenML metrics of the higher-rate variant were
unchanged. We kept the checkpoint at one million steps.

\section{Additional tables}\label{app:tables}

This appendix collects the results that complement the main tables, and the checks of the harness. \Cref{sec:setup},
\cref{sec:plain}, \cref{sec:cate} and \cref{sec:limits} rely on it. Unless stated otherwise, \ours{} is asked the
population query of \cref{eq:query}, and \pehe{} is in standard deviations of the outcome.

\begin{figure}[h]
\centering
\begin{tikzpicture}
\begin{axis}[width=0.8\textwidth, height=6cm, xlabel={share of context rows without overlap},
  ylabel={$\log$(\pehe{} \ours{} / \pehe{} TabPFN-S)}, xmin=-0.02, xmax=1.02,
  legend style={font=\footnotesize, at={(0.5,1.03)}, anchor=south, legend columns=2}, label style={font=\small}, tick label style={font=\small}]
\addplot[only marks, mark=*, mark size=0.8pt, gray!60] table[x=share, y=logratio] {tables/scatter_overlap.dat};
\addplot[only marks, mark=*, mark size=0.8pt, blue!70!black] table[x=share, y=logratio] {tables/scatter_four.dat};
\addplot[only marks, mark=triangle*, mark size=1.2pt, orange!90!black] table[x=share, y=logratio] {tables/scatter_medconf.dat};
\addplot[only marks, mark=square*, mark size=1pt, red!80!black] table[x=share, y=logratio] {tables/scatter_med.dat};
\addplot[black, dashed, domain=0:1] {0};
\legend{common effect / unobs.\ confounder, back-door / front-door / obs.\ confounder (both), mediator + confounder, obs.\ mediator}
\end{axis}
\end{tikzpicture}
\caption{Per study of the Do-PFN benchmark: share of context rows without overlap (defined in \cref{sec:cate})
against the log ratio of the \pehe{} of \ours{} to that of the TabPFN-3.5 S-learner (below zero: \ours{}
better).}\label{fig:overlap}
\end{figure}
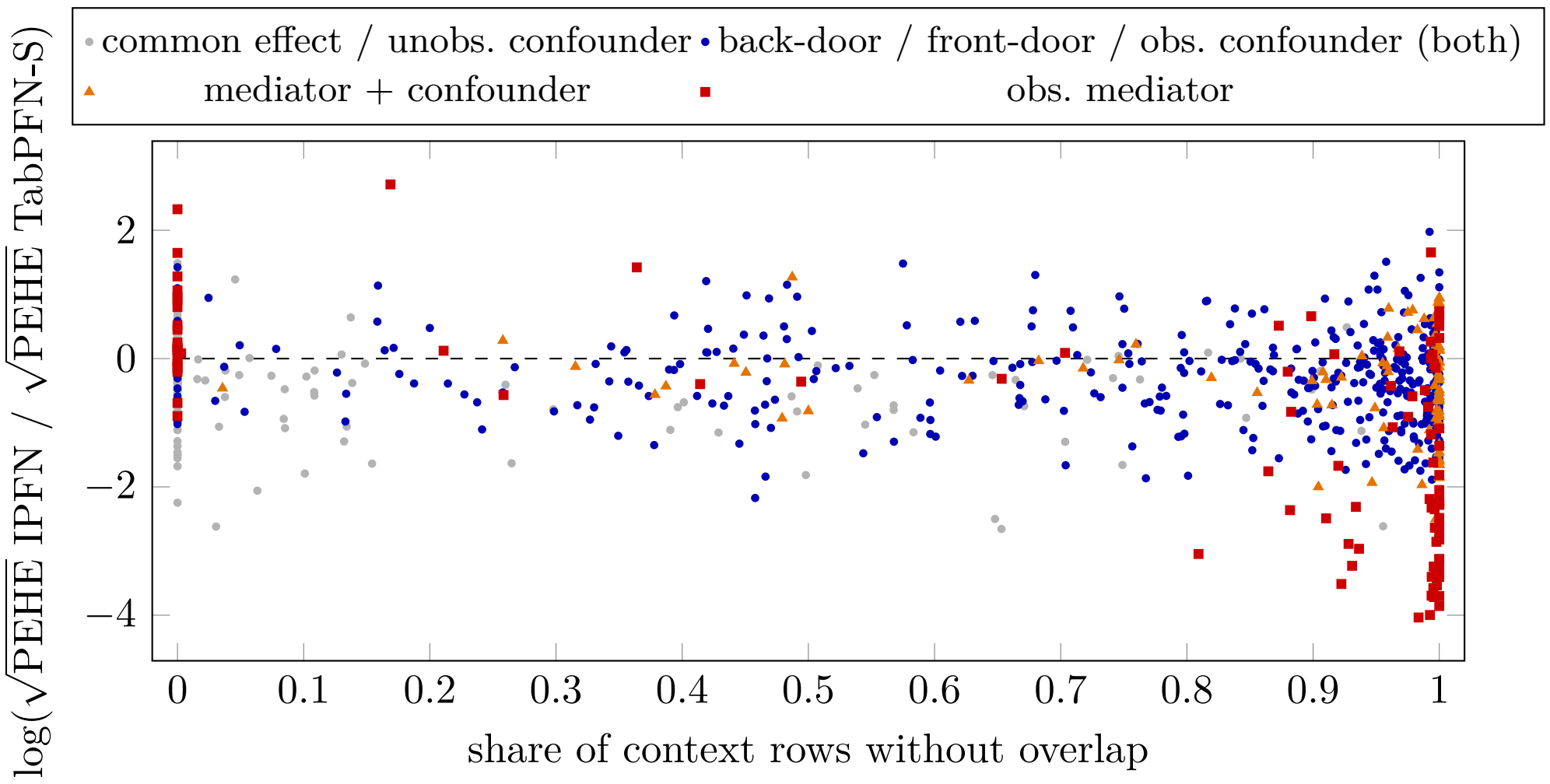

\begin{table}[h]
\centering
\caption{Median absolute error of the average effect, in standard deviations of the outcome; layout and marks as in
\cref{tab:cate}.}\label{tab:ate}
\resizebox{\textwidth}{!}{\begin{tabular}{lrrrrrrrrrrrrrr}
\toprule
 & \ours{} & \ours{} as S & TabPFN-S & TabPFN-T & GBM-S & X-learner & DR-learner & BART & BCF & DragonNet & Do-PFN & CausalPFN & CausalFM & $\hat\tau{=}0$ \\
\midrule
Back-door & 0.044 & 0.031$^{\dagger}$ & 0.053 & 0.309$^{\ast}$ & 0.069 & 0.117$^{\ast}$ & 0.072$^{\ast}$ & 0.073$^{\ast}$ & 0.071$^{\ast}$ & 0.169$^{\ast}$ & \textbf{0.018} & 0.258$^{\ast}$ & 0.327$^{\ast}$ & 0.063 \\
Front-door & 0.045 & 0.034 & 0.052 & 0.315$^{\ast}$ & 0.060 & 0.101$^{\ast}$ & 0.084 & 0.095$^{\ast}$ & 0.062 & 0.184$^{\ast}$ & \textbf{0.016}$^{\dagger}$ & 0.240$^{\ast}$ & 0.422$^{\ast}$ & 0.085 \\
Obs.\ confounder & 0.060 & 0.060 & 0.101$^{\ast}$ & 0.194$^{\ast}$ & 0.224$^{\ast}$ & 0.132$^{\ast}$ & 0.206$^{\ast}$ & 0.108$^{\ast}$ & 0.163$^{\ast}$ & 0.173$^{\ast}$ & \textbf{0.019}$^{\dagger}$ & 0.253$^{\ast}$ & 0.505$^{\ast}$ & 0.384$^{\ast}$ \\
Obs.\ confounder (small) & 0.061 & 0.056 & 0.109 & 0.175$^{\ast}$ & 0.268$^{\ast}$ & 0.109 & 0.261$^{\ast}$ & 0.128$^{\ast}$ & 0.213$^{\ast}$ & 0.216$^{\ast}$ & \textbf{0.021}$^{\dagger}$ & 0.214$^{\ast}$ & 0.590$^{\ast}$ & 0.429$^{\ast}$ \\
Mediator + confounder & 0.106 & 0.120 & 0.183$^{\ast}$ & 0.232$^{\ast}$ & 0.292$^{\ast}$ & 0.144 & 0.288$^{\ast}$ & 0.181$^{\ast}$ & 0.282$^{\ast}$ & 0.252$^{\ast}$ & \textbf{0.050}$^{\dagger}$ & 0.295$^{\ast}$ & 0.429$^{\ast}$ & 0.426$^{\ast}$ \\
Unobs.\ confounder & 0.231 & 0.446$^{\ast}$ & 0.480$^{\ast}$ & 0.550$^{\ast}$ & 0.300 & 0.410$^{\ast}$ & 0.526$^{\ast}$ & 0.397$^{\ast}$ & 0.386$^{\ast}$ & 0.472$^{\ast}$ & \textbf{0.118}$^{\dagger}$ & 0.502$^{\ast}$ & 0.316 & 0.278 \\
Obs.\ mediator & 0.083 & 0.340$^{\ast}$ & 0.533$^{\ast}$ & 0.114 & 0.241$^{\ast}$ & 0.098 & 0.804$^{\ast}$ & 0.342$^{\ast}$ & 0.892$^{\ast}$ & 0.568$^{\ast}$ & \textbf{0.036}$^{\dagger}$ & 0.102 & 1.474$^{\ast}$ & 2.033$^{\ast}$ \\
Common effect & 0.009 & 0.006$^{\dagger}$ & 0.006 & \textbf{0.004} & 0.025$^{\ast}$ & 0.015 & 0.018$^{\ast}$ & 0.007 & 0.010 & 0.018$^{\ast}$ & 0.005 & 0.015 & 0.259$^{\ast}$ & 0.326$^{\ast}$ \\
\midrule
IHDP (100 repl.) & 0.026 & 0.024 & 0.025 & 0.023 & 0.061$^{\ast}$ & 0.055$^{\ast}$ & 0.058$^{\ast}$ & 0.057$^{\ast}$ & 0.056$^{\ast}$ & 0.038$^{\ast}$ & 0.451$^{\ast}$ & \textbf{0.021} & 0.731$^{\ast}$ & 1.308$^{\ast}$ \\
ACIC 2016 (10 sim.) & 0.018 & \textbf{0.013} & 0.014 & 0.016 & 0.032 & 0.021 & 0.048 & 0.036 & 0.028 & 0.056 & 0.521 & 0.023 & 0.295 & 0.697 \\
\bottomrule
\end{tabular}
}
\end{table}

\begin{table}[h]
\centering
\caption{Mean \pehe{} for the cases of \cref{tab:cate} (no tests). The means show the tails that medians hide.}\label{tab:mean}
\resizebox{\textwidth}{!}{\begin{tabular}{lrrrrrrrrrrrrrr}
\toprule
 & \ours{} & \ours{} as S & TabPFN-S & TabPFN-T & GBM-S & X-learner & DR-learner & BART & BCF & DragonNet & Do-PFN & CausalPFN & CausalFM & $\hat\tau{=}0$ \\
\midrule
Back-door & 0.163 & \textbf{0.146} & 0.208 & 0.744 & 0.278 & 0.308 & 0.395 & 0.247 & 0.285 & 0.572 & 0.475 & 0.715 & 0.512 & 0.293 \\
Front-door & 0.148 & \textbf{0.130} & 0.155 & 0.761 & 0.275 & 0.284 & 0.393 & 0.204 & 0.233 & 0.491 & 0.160 & 0.676 & 0.531 & 0.331 \\
Obs.\ confounder & 0.300 & \textbf{0.291} & 0.368 & 0.680 & 0.595 & 0.455 & 0.751 & 0.370 & 0.498 & 0.535 & 0.459 & 0.687 & 0.831 & 0.826 \\
Obs.\ confounder (small) & \textbf{0.290} & 0.300 & 0.370 & 0.630 & 0.615 & 0.454 & 0.720 & 0.423 & 0.664 & 0.585 & 0.819 & 0.678 & 0.797 & 0.899 \\
Mediator + confounder & \textbf{0.358} & 0.377 & 0.494 & 0.713 & 0.604 & 0.457 & 0.762 & 0.456 & 0.680 & 0.816 & 0.559 & 0.801 & 0.778 & 0.780 \\
Unobs.\ confounder & 0.504 & 0.964 & 1.047 & 1.383 & 0.744 & 0.842 & 1.129 & 0.780 & 0.786 & 1.080 & \textbf{0.472} & 0.999 & 0.597 & 0.484 \\
Obs.\ mediator & 0.212 & 0.675 & 1.002 & 0.328 & 0.680 & 0.258 & 1.310 & 0.609 & 1.174 & 1.153 & \textbf{0.127} & 0.257 & 1.762 & 1.969 \\
Common effect & 0.062 & \textbf{0.059} & 0.065 & 0.063 & 0.211 & 0.168 & 0.247 & 0.091 & 0.092 & 0.108 & 0.548 & 0.145 & 0.549 & 0.805 \\
\midrule
IHDP (100 repl.) & 0.101 & \textbf{0.099} & 0.105 & 0.122 & 0.408 & 0.435 & 0.468 & 0.351 & 0.377 & 0.203 & 0.928 & 0.118 & 1.019 & 1.533 \\
ACIC 2016 (10 sim.) & 0.166 & \textbf{0.159} & 0.162 & 0.169 & 0.371 & 0.307 & 0.343 & 0.368 & 0.271 & 0.391 & 0.857 & 0.272 & 0.699 & 0.959 \\
\bottomrule
\end{tabular}
}
\end{table}

\begin{table}[h]
\centering
\caption{As \cref{tab:cate}, restricted to studies 31--100 of each Do-PFN family, which were first scored on the final
model (70 studies per family).}\label{tab:unseen}
\resizebox{\textwidth}{!}{\begin{tabular}{lrrrrrrrrrrrrrr}
\toprule
 & \ours{} & \ours{} as S & TabPFN-S & TabPFN-T & GBM-S & X-learner & DR-learner & BART & BCF & DragonNet & Do-PFN & CausalPFN & CausalFM & $\hat\tau{=}0$ \\
\midrule
Back-door & 0.092 & 0.063$^{\dagger}$ & 0.126 & 0.625$^{\ast}$ & 0.103 & 0.233$^{\ast}$ & 0.266$^{\ast}$ & 0.155$^{\ast}$ & 0.142$^{\ast}$ & 0.469$^{\ast}$ & \textbf{0.032}$^{\dagger}$ & 0.541$^{\ast}$ & 0.436$^{\ast}$ & 0.086 \\
Front-door & 0.080 & 0.074 & 0.103 & 0.557$^{\ast}$ & 0.139 & 0.170$^{\ast}$ & 0.255$^{\ast}$ & 0.145$^{\ast}$ & 0.111$^{\ast}$ & 0.354$^{\ast}$ & \textbf{0.034}$^{\dagger}$ & 0.593$^{\ast}$ & 0.469$^{\ast}$ & 0.156 \\
Obs.\ confounder & 0.135 & 0.129 & 0.182$^{\ast}$ & 0.345$^{\ast}$ & 0.341$^{\ast}$ & 0.269$^{\ast}$ & 0.443$^{\ast}$ & 0.238$^{\ast}$ & 0.275$^{\ast}$ & 0.392$^{\ast}$ & \textbf{0.042}$^{\dagger}$ & 0.455$^{\ast}$ & 0.603$^{\ast}$ & 0.559$^{\ast}$ \\
Obs.\ confounder (small) & 0.142 & 0.148 & 0.237$^{\ast}$ & 0.456$^{\ast}$ & 0.464$^{\ast}$ & 0.196$^{\ast}$ & 0.565$^{\ast}$ & 0.272$^{\ast}$ & 0.416$^{\ast}$ & 0.397$^{\ast}$ & \textbf{0.048}$^{\dagger}$ & 0.517$^{\ast}$ & 0.655$^{\ast}$ & 0.575$^{\ast}$ \\
Mediator + confounder & 0.171 & 0.209 & 0.279$^{\ast}$ & 0.425$^{\ast}$ & 0.439$^{\ast}$ & 0.193 & 0.534$^{\ast}$ & 0.246$^{\ast}$ & 0.462$^{\ast}$ & 0.680$^{\ast}$ & \textbf{0.077}$^{\dagger}$ & 0.701$^{\ast}$ & 0.519$^{\ast}$ & 0.574$^{\ast}$ \\
Unobs.\ confounder & 0.409 & 0.879$^{\ast}$ & 0.925$^{\ast}$ & 1.013$^{\ast}$ & 0.635$^{\ast}$ & 0.729$^{\ast}$ & 0.900$^{\ast}$ & 0.710$^{\ast}$ & 0.761$^{\ast}$ & 0.939$^{\ast}$ & \textbf{0.270}$^{\dagger}$ & 0.896$^{\ast}$ & 0.463 & 0.357 \\
Obs.\ mediator & 0.142 & 0.382$^{\ast}$ & 0.557$^{\ast}$ & 0.153 & 0.315$^{\ast}$ & 0.131 & 1.033$^{\ast}$ & 0.398$^{\ast}$ & 0.756$^{\ast}$ & 0.591$^{\ast}$ & \textbf{0.083}$^{\dagger}$ & 0.125 & 1.563$^{\ast}$ & 2.074$^{\ast}$ \\
Common effect & 0.026 & 0.024 & 0.025 & 0.026 & 0.098$^{\ast}$ & 0.083$^{\ast}$ & 0.110$^{\ast}$ & 0.054$^{\ast}$ & 0.057$^{\ast}$ & 0.090$^{\ast}$ & \textbf{0.019} & 0.045$^{\ast}$ & 0.494$^{\ast}$ & 0.571$^{\ast}$ \\
\bottomrule
\end{tabular}
}
\end{table}

\begin{table}[h]
\centering\small
\caption{\ours{} with and without the query unit's own observed treatment: median \pehe{}. With the own treatment the model is
significantly worse ($^{\ast}$) or better ($^{\dagger}$) than with the population query (paired Wilcoxon,
Holm-corrected within the table).}\label{tab:factual}
\begin{tabular}{lrr}
\toprule
 & population query & own treatment given \\
\midrule
Back-door & \textbf{0.090} & \textbf{0.090}$^{\ast}$ \\
Front-door & \textbf{0.094} & 0.097$^{\ast}$ \\
Obs.\ confounder & \textbf{0.124} & 0.125$^{\ast}$ \\
Obs.\ confounder (small) & \textbf{0.124} & 0.138 \\
Mediator + confounder & \textbf{0.171} & 0.183 \\
Unobs.\ confounder & 0.398 & \textbf{0.394}$^{\dagger}$ \\
Obs.\ mediator & \textbf{0.126} & 0.139$^{\ast}$ \\
Common effect & \textbf{0.026} & 0.028$^{\ast}$ \\
\midrule
IHDP (100 repl.) & 0.092 & \textbf{0.091} \\
ACIC 2016 (10 sim.) & 0.163 & \textbf{0.162} \\
\bottomrule
\end{tabular}

\end{table}

\paragraph{Average effect, means and unseen studies.} \Cref{tab:ate,tab:mean} complement the main table. On the
average effect \ours{} has no advantage over the TabPFN-3.5 learners on ACIC and IHDP. \Cref{tab:unseen} repeats the
main table on the studies that were not seen during development. The pattern is the same in direction, but against the
TabPFN-3.5 S-learner \ours{} is significantly better on five families instead of six: the back-door difference is no longer
significant.

\paragraph{Population query against the unit's own treatment.} \Cref{tab:factual} shows that giving \ours{} the unit's
own treatment, as in our development runs, makes almost no difference to the medians. The largest change is on the
observed-confounder (small) family (0.124 against 0.138). The marks in \cref{tab:factual} show where the paired tests
nevertheless find a significant difference (\cref{sec:setup}).

\paragraph{IHDP in the original units.} The literature reports the mean \pehe{} over replications in the units of the
outcome. On the 100 replications, out of sample, the mean \pehe{} is 0.45 for the TabPFN-3.5 S-learner, 0.53 for \ours{}, 0.58
for CausalPFN, 3.27 for the X-learner, 5.86 for CausalFM and 6.6 for Do-PFN. The mean is dominated by a few
replications with heavy-tailed effects. In medians of the standardised error (\cref{tab:cate}) \ours{} and the
TabPFN-3.5 S-learner are tied.

\paragraph{CausalFM on its own test tables.} On the ten synthetic test tables released with CausalFM, its mean
\pehe{} in the original units is 0.48. The TabPFN-3.5 S-learner and \ours{} both have 0.43; the value for \ours{} was measured at
an intermediate checkpoint.

\paragraph{Near-deterministic worlds and ordinary prediction.} This paragraph compares the main run with the ablation
arm without near-deterministic worlds (\cref{sec:ablations}), at 32\% of training. On the four OpenML tables that
motivated the ingredient, the loss with / without it is: wave energy 0.0403 / 0.0512 (pinball), auction verification
0.0188 / 0.0205, naval propulsion 0.0213 / 0.0220, balance scale 0.046 / 0.066 (log-loss). TabPFN-3.5 itself is
better on all four (0.0400, 0.0123, 0.0123, 0.034), on two of them by a factor of 1.5 or more.

\paragraph{Held-out studies from our own prior.} These numbers are for queries that include the unit's own treatment.
On 240 studies drawn from the study worlds and 240 from the hard-study regime, none of them used in training, \ours{}
has median \pehe{} 0.186 and 0.214. The TabPFN-3.5 S-learner has 0.198 and 0.220. On the subsets without an effect or with a
constant effect it is about twice as accurate (0.028 against 0.056 and 0.062).

\section{Benchmarks added after the first evaluation}\label{app:blind}

This appendix describes three sets of cases that were added after the model and the first draft of the evaluation
were finished. \Cref{sec:blind} relies on it for the wind tunnel and RealCause Lalonde, and \cref{sec:chambers,sec:fusion}
for the corrected hidden-confounder cases of the light tunnel. The construction of each set was fixed in code before
any method was run on it, and each was run once. Only the first two are blind benchmarks. The third rebuilds the
light-tunnel hidden-confounder cases from data inspected during development.

\paragraph{Wind tunnel.} The wind tunnel is the second device of Causal Chambers \citep{gamella2025chambers}. It has
two fans, a hatch, and sensors for fan speed, motor current, air pressure at three positions and sound. We use the
experiment in which the load of the intake fan is set to a fresh uniformly random level every 100 samples while
everything else is fixed (\texttt{random\_loads\_intake} of the dataset \texttt{wt\_bernoulli\_v1}). A unit is one
such block, with every sensor averaged over the second half of the block. The three tunnel barometers are taken
relative to the ambient barometer. This gives 1{,}978 units. As in the light tunnel, a continuous variable becomes
the treatment ``above its median'', and outcomes are in units of their standard deviation.

The cases are enumerated from the published ground-truth graph, in which every sensor is a leaf and the fan load is a
parent of all eight sensors used. A \emph{true-cause} case takes the fan load, randomised by the device, as the
treatment and one of the eight sensors as the outcome; the truth is the difference of group means over all blocks. A
\emph{non-cause} case takes one sensor's reading as the treatment and another sensor as the outcome, for all 56
ordered pairs; the truth is zero, and the fan load is either hidden or in the table. The ambient pressure is a column
in every case. Each case has 1{,}000 context and 300 query units. ``Not a cause'' is meant in the sense of the
device's ground truth: changing a reading through its sensor leaves the other sensors alone. The physical quantities
are coupled through the fan, and that coupling is exactly the hidden common cause.

\paragraph{RealCause Lalonde.} We use the 100 tables each for the CPS and PSID comparison groups that were sampled
from the generative models of RealCause \citep{neal2020realcause} and are distributed with the CausalPFN code. They are
split as in its benchmark script: a random 90\% of the rows as context and the remaining 10\% as queries, with the same
seeds. The tables have eight covariates; those for CPS have 16{,}177 rows with 1.1\% treated, those for PSID 2{,}675
rows with about 7\% treated. \ours{} and the TabPFN-3.5 learners subsample contexts above 8{,}192 rows.

\paragraph{Correction of the hidden-confounder cases of the light tunnel.} In the first version of these cases the
context kept reference rows in which the treated light source moves together with a second, hidden source. The truth
and the ``experimental'' rows were taken from the remaining rows. In those remaining rows the two sources are
negatively correlated ($-0.42$), so neither the truth nor the added rows were unconfounded. For red light on the
current sensor, for example, the value used was 0.42 where the effect in the randomised reference run is 0.77. In the
corrected cases a uniformly random hold-out of the reference run supplies the queries and the experimental rows. The
confounded context is selected from the other rows as before, and the truth is the difference of group means over the
whole reference run. There are five draws for each of six (treatment, outcome) pairs. All numbers for these cases in
the paper are from the corrected set. The qualitative conclusions did not change, but the numbers did: for example,
with 150 flagged rows the error of \ours{} is 0.13, not 0.08, and $\hat\tau = 0$ is no longer the best estimate
without experimental rows.

\begin{table}[h]
\centering
\caption{As \cref{tab:cate} with all methods, including \ours{} used as a T-learner, the T-learner with boosting,
the causal forest and linear DML.}\label{tab:cate-full}
\resizebox{\textwidth}{!}{\begin{tabular}{lrrrrrrrrrrrrrrrrrr}
\toprule
 & \ours{} & \ours{} as S & \ours{} as T & TabPFN-S & TabPFN-T & GBM-S & GBM-T & X-learner & DR-learner & Causal forest & Linear DML & BART & BCF & DragonNet & Do-PFN & CausalPFN & CausalFM & $\hat\tau{=}0$ \\
\midrule
Back-door & 0.090 & 0.059$^{\dagger}$ & 0.428$^{\ast}$ & 0.114$^{\ast}$ & 0.563$^{\ast}$ & 0.139$^{\ast}$ & 1.072$^{\ast}$ & 0.174$^{\ast}$ & 0.261$^{\ast}$ & 10.4$^{\ast}$ & 0.676$^{\ast}$ & 0.135$^{\ast}$ & 0.142$^{\ast}$ & 0.418$^{\ast}$ & \textbf{0.031}$^{\dagger}$ & 0.541$^{\ast}$ & 0.418$^{\ast}$ & 0.127 \\
Front-door & 0.094 & 0.070 & 0.373$^{\ast}$ & 0.103 & 0.484$^{\ast}$ & 0.154$^{\ast}$ & 1.007$^{\ast}$ & 0.172$^{\ast}$ & 0.268$^{\ast}$ & 6.845$^{\ast}$ & 0.467$^{\ast}$ & 0.160$^{\ast}$ & 0.121$^{\ast}$ & 0.360$^{\ast}$ & \textbf{0.040}$^{\dagger}$ & 0.547$^{\ast}$ & 0.477$^{\ast}$ & 0.156$^{\ast}$ \\
Obs.\ confounder & 0.124 & 0.131 & 0.313$^{\ast}$ & 0.217$^{\ast}$ & 0.413$^{\ast}$ & 0.404$^{\ast}$ & 0.894$^{\ast}$ & 0.269$^{\ast}$ & 0.487$^{\ast}$ & 6.868$^{\ast}$ & 0.600$^{\ast}$ & 0.238$^{\ast}$ & 0.345$^{\ast}$ & 0.338$^{\ast}$ & \textbf{0.044}$^{\dagger}$ & 0.468$^{\ast}$ & 0.629$^{\ast}$ & 0.568$^{\ast}$ \\
Obs.\ confounder (small) & 0.124 & 0.129 & 0.288$^{\ast}$ & 0.215$^{\ast}$ & 0.432$^{\ast}$ & 0.464$^{\ast}$ & 0.992$^{\ast}$ & 0.222$^{\ast}$ & 0.545$^{\ast}$ & 6.495$^{\ast}$ & 0.698$^{\ast}$ & 0.240$^{\ast}$ & 0.411$^{\ast}$ & 0.434$^{\ast}$ & \textbf{0.049}$^{\dagger}$ & 0.497$^{\ast}$ & 0.670$^{\ast}$ & 0.585$^{\ast}$ \\
Mediator + confounder & 0.171 & 0.209 & 0.385$^{\ast}$ & 0.255$^{\ast}$ & 0.426$^{\ast}$ & 0.441$^{\ast}$ & 0.887$^{\ast}$ & 0.257$^{\ast}$ & 0.523$^{\ast}$ & 1.018$^{\ast}$ & 5.607$^{\ast}$ & 0.253$^{\ast}$ & 0.450$^{\ast}$ & 0.630$^{\ast}$ & \textbf{0.090}$^{\dagger}$ & 0.622$^{\ast}$ & 0.511$^{\ast}$ & 0.575$^{\ast}$ \\
Unobs.\ confounder & 0.398 & 0.840$^{\ast}$ & 1.066$^{\ast}$ & 0.833$^{\ast}$ & 1.013$^{\ast}$ & 0.634$^{\ast}$ & 0.855$^{\ast}$ & 0.729$^{\ast}$ & 0.891$^{\ast}$ & 1.329$^{\ast}$ & 0.971$^{\ast}$ & 0.668$^{\ast}$ & 0.670$^{\ast}$ & 0.939$^{\ast}$ & \textbf{0.304}$^{\dagger}$ & 0.931$^{\ast}$ & 0.432 & 0.366 \\
Obs.\ mediator & 0.126 & 0.382$^{\ast}$ & 0.665$^{\ast}$ & 0.604$^{\ast}$ & 0.185$^{\ast}$ & 0.282$^{\ast}$ & 0.136 & 0.157 & 0.858$^{\ast}$ & 0.866$^{\ast}$ & 1.274$^{\ast}$ & 0.363$^{\ast}$ & 0.900$^{\ast}$ & 0.627$^{\ast}$ & \textbf{0.083}$^{\dagger}$ & 0.160 & 1.503$^{\ast}$ & 2.033$^{\ast}$ \\
Common effect & 0.026 & 0.025$^{\dagger}$ & 0.022 & 0.025 & 0.027 & 0.116$^{\ast}$ & 0.204$^{\ast}$ & 0.095$^{\ast}$ & 0.113$^{\ast}$ & 0.076$^{\ast}$ & 0.090$^{\ast}$ & 0.054$^{\ast}$ & 0.057$^{\ast}$ & 0.090$^{\ast}$ & \textbf{0.020} & 0.045$^{\ast}$ & 0.456$^{\ast}$ & 0.590$^{\ast}$ \\
\midrule
IHDP (100 repl.) & 0.092 & \textbf{0.090} & 0.125$^{\ast}$ & 0.101 & 0.128$^{\ast}$ & 0.371$^{\ast}$ & 0.274$^{\ast}$ & 0.421$^{\ast}$ & 0.441$^{\ast}$ & 0.463$^{\ast}$ & 0.405$^{\ast}$ & 0.331$^{\ast}$ & 0.357$^{\ast}$ & 0.185$^{\ast}$ & 0.892$^{\ast}$ & 0.116$^{\ast}$ & 1.016$^{\ast}$ & 1.500$^{\ast}$ \\
ACIC 2016 (10 sim.) & 0.163 & 0.159 & \textbf{0.134} & 0.160 & 0.147 & 0.343 & 0.330 & 0.304 & 0.335 & 0.331 & 0.567 & 0.379 & 0.242 & 0.347 & 0.810 & 0.237 & 0.664 & 0.867 \\
\bottomrule
\end{tabular}
}
\end{table}

\section{Reproducibility}

This appendix states how the tables were produced, what is released and under which licences, and how much compute
the work used. It supports the statement in \cref{sec:limits} on the licence of the weights.

\paragraph{Tables.} Every table in this paper except \cref{tab:openml,tab:chambers-cont,tab:timeline,tab:design,tab:estimands}
and the lower rows of \cref{tab:abl} is written by a script from the score files produced by the evaluation code. Each case is exported once, and every method is run on that same exported case.

\paragraph{Code and weights.} The release contains the code of the prior, the model, training and evaluation; the
scripts that build every benchmark from its public source; and the score files behind the tables. It is published
under the Apache License 2.0 at \url{https://github.com/andrijaster/IPFN}. The weights of the final checkpoint (step 1{,}000{,}000) are
released there as well. They are a derivative of TabPFN-3.5 and are distributed under the TABPFN-3.5 License v1.0 of
Prior Labs. That licence permits non-commercial use only and excludes hosted or API services. The release carries the
licence text and the attribution and modification notice that the licence requires. The benchmarks and the baselines
are not redistributed; the repository lists their sources and versions (\cref{app:baselines} gives the versions and
settings used).

\paragraph{Compute.} All training ran on NVIDIA H200 GPUs. The jobs of the main run took about 1{,}300 GPU-hours over
ten and a half days. They used eight GPUs for the first 54{,}000 steps and six afterwards, at times four
(\cref{tab:timeline}). About 125 of these GPU-hours went to two short branches (116{,}000 steps in all) that ran inside
the same allocations: one with half of the study worlds drawn from the hard regime and one with a three times higher
peak learning rate for the pretrained weights, each from step 482{,}000 to 540{,}000, so the main run itself took about 1{,}170. The ablation arms (two seeds each), the two
prediction-only controls (\cref{sec:plain,sec:source}) and the GPU evaluations took about 900 GPU-hours more, about
2{,}200 in total. The classical and Bayesian baselines and the amortised competitors ran on CPUs
(\cref{app:baselines}).

\end{document}